\documentclass{article}

\PassOptionsToPackage{numbers, compress}{natbib}
\usepackage[main, final]{neurips_2026}
\usepackage[utf8]{inputenc} % allow utf-8 input
\usepackage[T1]{fontenc}    % use 8-bit T1 fonts
\usepackage{hyperref}       % hyperlinks
\usepackage{url}            % simple URL typesetting
\usepackage{booktabs}       % professional-quality tables
\usepackage{amsfonts}       % blackboard math symbols
\usepackage{nicefrac}       % compact symbols for 1/2, etc.
\usepackage{microtype}      % microtypography
\usepackage[table]{xcolor}  % colors and table coloring

\usepackage{multirow}
\usepackage{pdflscape}
\usepackage{graphicx}
\usepackage{amsmath}
\usepackage{amssymb}
\usepackage{algorithm}
\usepackage{listings}
\usepackage{enumitem}

\definecolor{codebg}{RGB}{245,245,245}
\definecolor{codegreen}{RGB}{0,128,0}
\newcommand{\meanstd}[2]{%
  \begin{tabular}[c]{@{}c@{}}#1\\$\pm #2$\end{tabular}%
}

\title{STEMFly: Enhancing UAV Vision-Language Navigation via Sensor Grounding, Temporal Diversity and Episodic Memory}

\author{%
  \textbf{Guangdao Zhu\textsuperscript{1}},
  \textbf{Xu Chen\thanks{Corresponding Author}\hspace{0.4em}\textsuperscript{1}},
  \textbf{Shuhong Hou\textsuperscript{1}},
  \textbf{Weili Guan\textsuperscript{1,2}}, \\
  \textbf{Bin Chen\textsuperscript{1,2}},
  \textbf{Yaowei Wang\textsuperscript{1,2}},
  \textbf{Xiang Deng\textsuperscript{1,2}} \\
  \textsuperscript{1}Harbin Institute of Technology, Shenzhen \textsuperscript{2}Pengcheng Laboratory \\
  \small{\texttt{\{2023112380, 2023112829\}@stu.hit.edu.cn, lanncx@gmail.com,}} \\
  \small{\texttt{\{guanweili, chenbin2021, dengxiang\}@hit.edu.cn, wangyw@pcl.ac.cn}}
}

\begin{document}
% Start author footnotes at the dagger, the second symbol in \fnsymbol.
\setcounter{footnote}{1}
\maketitle
\setcounter{footnote}{0}
\begin{abstract}
Despite rapid progress in indoor vision-and-language navigation (VLN), its aerial counterpart remains significantly more challenging and underexplored. In this setting, unmanned aerial vehicles (UAVs) must interpret free-form instructions and traverse kilometer-scale outdoor environments. Although recent UAV-VLN methods have shown promising results, they often fail to fully exploit contextual signals across modality, time, and prior experience. This limitation manifests in three aspects: predominant reliance on RGB-only inputs, discrete-frame inputs unable to capture temporal dynamics, and lack of episodic memory. To this end, we propose STEMFly, a unified framework grounded in \textbf{S}ensor signals, \textbf{T}emporal diversity, and \textbf{E}pisodic \textbf{M}emory. 
Our framework remedies the above shortcomings with tailored designs. We first incorporate multimodal sensor cues and embed them into semantically grounded language representations to break the reliance on pure RGB inputs. We then select informative observations based on visual diversity to construct temporally enriched sequences and capture underlying temporal dynamics. Finally, we introduce episodic memory retrieval to verify navigation results and produce more reliable termination judgments.
Beyond methodological advances, we address systematic annotation inconsistencies in the OpenUAV benchmark and release an updated evaluation protocol. Evaluated on the original OpenUAV benchmark, our approach surpasses the prior state-of-the-art TravelUAV, yielding absolute gains of 7.89\% in Success Rate (SR) and 6.32\% in Success Weighted by Path Length (SPL), alongside a navigation error reduction of 9.25 meters on the full Test Unseen Object split. Consistent performance improvements are further validated on our rectified benchmark. These results highlight that holistic contextual grounding integrating multimodal sensing, temporal modeling, and episodic memory is essential for advancing UAV-VLN performance. Our code is available at \url{https://github.com/iLearn-Lab/NeurIPS26-STEMFly}.
\end{abstract}

\section{Introduction}
Vision-and-Language Navigation (VLN), a cornerstone of embodied intelligence, enables autonomous agents to interpret natural language instructions and navigate toward designated targets~\cite{zhou2024navgpt,anderson2021sim,pashevich2021episodic}.
As the aerial counterpart of VLN, UAV-VLN empowers Unmanned Aerial Vehicles (UAVs) with transformative real-world potential to carry out high-stakes missions, including aerial surveillance and emergency response in complex, ground-inaccessible environments, thus drawing considerable research attention~\cite{liu2023aerialvln,sautenkov2025uav,cai2025flightgpt,zhang2025logisticsvln,li2025skyvln}.

Since R2R~\cite{anderson2018vision} established the foundational VLN benchmark in discrete indoor settings, the field has progressively expanded toward open-world environments. AerialVLN~\cite{liu2023aerialvln} and AVDN~\cite{fan2023aerial} first extended language-guided navigation to UAV platforms, and CityNav~\cite{lee2025citynav} further scaled this paradigm to kilometer-level urban scenes. More recently, LLM-augmented approaches~\cite{gao2024exploring, wang2025traveluav, zhang2025citynavagent, jiang2025longfly} have significantly advanced long-horizon planning and semantic understanding in aerial settings. 
% Despite these advances, a systematic limitation persists: existing methods predominantly operate on single-step RGB observations, neglecting rich contextual signals across sensor modalities, temporal observation sequences, and historical navigation experience---a gap that directly undermines navigation reliability and termination precision.
Despite these advances, existing UAV-VLN methods share three systematic limitations rooted in the insufficient exploitation of available contextual signals:
\noindent\textit{\textbf{1) Limited Modality.}} Current methods rely mainly on RGB visual streams, overlooking the rich sensor signals---such as altitude, heading, and velocity---that UAV platforms inherently provide. These signals encode navigation-critical state information, which cannot be reliably inferred from visual observations alone. This creates a notable perceptual gap between the agent's visual perception and the state measurements provided by onboard sensors.
\noindent\textit{\textbf{2) Temporal redundancy.}} Existing methods mostly take only the latest single frame as visual input and fail to capture temporal dynamics along the navigation trajectory. Sequential or uniform frame sampling leads to heavily redundant observations and may overlook crucial viewpoint transitions, thereby impairing the agent's ability to perform context-aware instruction grounding.
\noindent\textit{\textbf{3) Missing episodic verification.}} Current methods make termination decisions merely based on instantaneous matching between visual observations and language instructions, while neglecting accumulated navigation experience. Lacking episodic memory, agents cannot cross-check potential stopping points against historical successful navigation patterns, which frequently causes false-positive terminations, increases navigation errors and degrades overall success rates.

To holistically address these limitations, we propose \textbf{STEMFly}, a unified framework grounded in \textbf{S}ensor signals, \textbf{T}emporal diversity, and \textbf{E}pisodic \textbf{M}emory. STEMFly comprises three tightly coupled components. \textbf{Sensor-Augmented Prompt Injection (SAPI)} converts onboard sensor readings---including depth estimates and IMU measurements---into structured language prompts directly interpretable by the navigation model, bridging the modality gap without requiring additional cross-modal alignment modules. \textbf{Temporal-Diversity Frame Selection (TDFS)} selects historical frames that maximize observation diversity, ensuring the agent's context window captures critical viewpoint transitions rather than redundant consecutive frames. \textbf{Memory-Augmented Success Verification (MASV)} maintains an episodic memory of representative frames from historically successful trajectories and retrieves semantically similar records at inference time to cross-verify termination decisions, substantially reducing false-positive stops. Equipped with these dedicated designs, we construct a unified holistic contextual grounding paradigm, which enables the agent to synergistically integrate perceptual cues across modalities, temporal evolution, and long-term navigation experience.

The main contributions of this paper are summarized as follows:
\begin{itemize}[leftmargin=*, nosep]
    \setlength{\itemsep}{0pt}
    \setlength{\parsep}{0pt}
    \setlength{\parskip}{0pt}
    \item We propose \textbf{STEMFly}, a unified UAV-VLN framework grounded in holistic contextual grounding, which simultaneously addresses insufficient multi-modal sensing, inadequate temporal modeling, and absent episodic verification.
    \item We introduce three components: \textbf{SAPI} for converting sensor readings into language prompts, \textbf{TDFS} for diversity-aware frame selection, and \textbf{MASV} for episodic-memory-based termination verification.
    \item We identify and rectify systematic annotation inconsistencies in the OpenUAV benchmark that compromise fair cross-method comparison, and publicly release a corrected evaluation protocol for community-wide use.
    \item Experiments demonstrate that STEMFly, built on LLaVA-1.5-7B, substantially outperforms same-generation baselines and remains competitive with concurrent methods powered by the considerably stronger Qwen-2.5-3B, establishing modular contextual grounding as an effective and backbone-agnostic improvement strategy.
\end{itemize}

\section{Related work}
\subsection{Vision-and-Language navigation for UAVs}
Vision-and-Language Navigation (VLN) requires agents to interpret natural language instructions and navigate toward specified targets~\cite{anderson2018vision}. Early approaches addressed indoor scenarios using discrete graph-based~\cite{hong2020recurrent, chen2022think} or continuous navigation~\cite{krantz2020beyond}, leveraging cross-modal attention and transformer architectures. Recent research extends VLN to outdoor environments and UAV platforms, introducing fundamentally greater challenges, including 3D spatial reasoning, continuous flight dynamics, and long-range instruction grounding.

Among UAV-VLN methods, AerialVLN~\cite{liu2023aerialvln} and AVDN~\cite{fan2023aerial} established foundational benchmarks, while OpenUAV~\cite{wang2025traveluav} and CityNav~\cite{lee2025citynav} scaled the task to more realistic environments. Recent approaches leveraging large language models have advanced the field. STMR~\cite{gao2024exploring} performs zero-shot navigation via online 2D semantic mapping, CityNavAgent~\cite{zhang2025citynavagent} decomposes navigation into hierarchical sub-goals, and LongFly~\cite{jiang2025longfly} introduces spatiotemporal context compression for long-horizon navigation. 
However, existing methods underutilize contextual information, and simply increasing backbone capacity yields limited gains. STEMFly addresses these gaps in a unified framework and achieves substantial improvements over stronger backbones, highlighting the importance of architectural design over backbone scaling.
% Despite these advances, existing methods underutilize contextual information: non-RGB modalities are largely ignored, temporal frame selection lacks diversity, and termination decisions do not employ episodic verification. Simply increasing backbone capacity yields limited gains—LongFly(BS), which replaces the backbone with Qwen-2.5-3B without spatiotemporal or memory modules, improves SR by only 1.42\% over TravelUAV. In contrast, STEMFly addresses all three contextual gaps within a unified framework, achieving a 6.44\% SR improvement over LongFly(BS) while operating on the weaker LLaVA-1.5-7B backbone, demonstrating that architectural design offers an orthogonal and more effective improvement axis than backbone scaling alone.

\subsection{Multimodal sensing and temporal modeling}
Traditional UAV navigation fuses depth cameras and IMUs through geometric estimators~\cite{weiss2012versatile} for low-level control, but these methods cannot interpret semantic language instructions. Recent VLMs have explored non-RGB modalities. PaLM-E~\cite{driess2023palm} embeds continuous sensor observations as tokens, and ImageBind~\cite{girdhar2023imagebind} learns a cross-modal embedding space, but both require full or partial retraining for each new sensor configuration. In addition, implicit cross-modal alignment introduces substantial computational overhead, limiting real-time UAV deployment. STEMFly addresses these challenges by converting depth and IMU readings into natural language prompts, enabling training-free multimodal grounding with frozen VLMs at minimal inference cost.

For temporal modeling, uniform frame sampling~\cite{bertasius2021space} produces severe redundancy during high-speed UAV flight, where consecutive frames at 10 FPS may differ by less than one meter in viewpoint. LongFly~\cite{jiang2025longfly} compresses long observation histories via slot-based aggregation, but does not explicitly maximize frame diversity. STEMFly mitigates this by admitting frames into the context window only when their minimum patch-wise similarity falls below a threshold, ensuring that each historical observation contributes distinct information without task-specific training.
% Traditional UAV navigation fuses depth cameras and IMUs via geometric estimators~\cite{weiss2012versatile} for low-level control, which cannot process semantic language instructions. Recent VLMs have explored non-RGB modalities: PaLM-E~\cite{driess2023palm} embeds continuous sensor observations as tokens, and ImageBind~\cite{girdhar2023imagebind} learns a cross-modal embedding space---but both require full or partial retraining for each new sensor configuration. Beyond the retraining cost, these implicit cross-modal alignment approaches impose non-trivial computational overhead that is ill-suited to the latency constraints of real-time UAV deployment. SAPI resolves both issues by converting depth and IMU readings into natural language prompts, enabling training-free multimodal grounding with any frozen VLM while introducing negligible additional inference cost.
 
% For temporal modeling, uniform frame sampling~\cite{bertasius2021space} introduces severe redundancy during high-speed UAV flight, where consecutive frames at 10\,FPS may differ by less than 1\,m in viewpoint. LongFly~\cite{jiang2025longfly} compresses long observation histories via slot-based aggregation, yet does not explicitly maximize frame diversity. TDFS fills this gap by admitting frames into the context window only when minimum patch-wise similarity falls below a threshold, ensuring each historical observation contributes maximally distinct information without task-specific training.

\subsection{Episodic memory and goal verification}
Episodic memory has proven effective for long-horizon embodied tasks. Scene Memory Transformer~\cite{fang2019scene} stores encoded observations and uses attention to exploit long-term history, and FILM~\cite{min2021film} accumulates interaction history to support instruction following. In VLN, termination decisions typically rely on distance thresholds or learned stop actions~\cite{anderson2018vision}, which are unreliable for abstract aerial goals that cannot be verified by proximity alone. Open-vocabulary detectors such as Grounding DINO~\cite{liu2023grounding} improve target detection but remain vulnerable to single-frame false positives. CityNavAgent~\cite{zhang2025citynavagent} maintains a global waypoint memory, but it records spatial positions rather than the visual-semantic characteristics of successful terminations. STEMFly addresses this gap by storing representative appearance frames from historically successful stops and requiring both a detection signal and high visual similarity before issuing a stop, substantially reducing false-positive terminations.
% Episodic memory has proven effective in long-horizon embodied tasks: Scene Memory Transformer~\cite{fang2019scene} stores visited locations for loop closure, and FILM~\cite{min2021film} accumulates interaction history for instruction following. In VLN, termination decisions rely on distance thresholds or learned stop actions~\cite{anderson2018vision}, which fail for abstract aerial goals that cannot be verified by proximity alone. Open-vocabulary detectors such as Grounding DINO~\cite{liu2023grounding} improve target detection but remain prone to single-frame false positives due to transient visual ambiguities. CityNavAgent~\cite{zhang2025citynavagent} maintains a global waypoint memory to revisit known locations, but its memory operates at the \emph{spatial-position} level---recording \emph{where} the agent has been rather than \emph{what successful termination looks like}. MASV operates at the \emph{visual-semantic} level, storing representative appearance frames from historically successful terminations indexed by object category. This distinction in memory granularity is fundamental: position-level memory supports re-visitation but cannot validate whether the current visual scene is semantically consistent with past successful stops. MASV addresses exactly this gap by requiring both a Grounding DINO detection signal and high cosine similarity to accumulated visual memory before issuing a stop---substantially reducing false-positive terminations.

\section{Methods}
% \subsection{Problem Formulation}
Given a natural language instruction $\mathcal{L}$, the UAV navigates through a sequence of steps $t = 1, 2, \ldots, T$. At each step $t$, the agent receives multi-view visual observations $\mathcal{V}_t = \{v_t^{\text{front}},\ v_t^{\text{left}},\ v_t^{\text{right}},\ v_t^{\text{down}},\ v_t^{\text{rear}}\}$ from five onboard cameras, together with its 6-DoF pose $Q_t = (x_t,\ y_t,\ z_t,\ \phi_t,\ \theta_t,\ \psi_t)$, where $(x_t, y_t, z_t)$ denotes the 3D position and $(\phi_t, \theta_t, \psi_t)$ the roll, pitch, and yaw angles, respectively. A vision-and-language model processes $\mathcal{L}$, $\mathcal{V}_t$, and $Q_t$ to predict a relative displacement waypoint $\mathbf{p}_t = (\Delta x_t,\ \Delta y_t,\ \Delta z_t)$. Navigation proceeds iteratively until the agent issues a termination signal declaring task completion, which is deemed successful if the final position lies within 20 meters of the target.

% \subsection{STEMFly Overview}
\begin{figure}
  \centering
  \includegraphics[width=\linewidth]{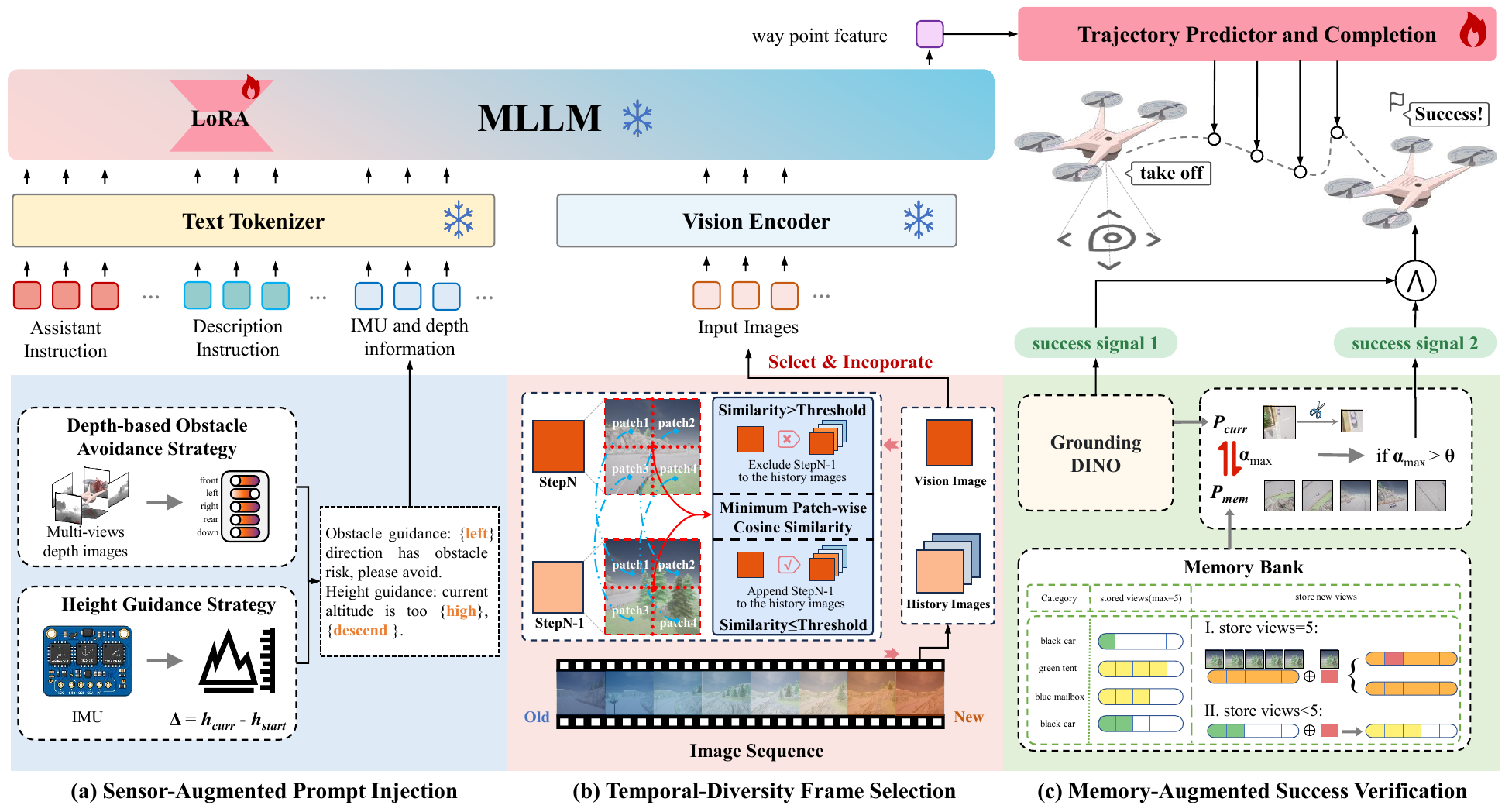}
  \caption{\textbf{Overview of STEMFly's Navigation LLM framework.}
  STEMFly integrates three components to support long-horizon UAV navigation. (a) Sensor-Augmented Prompt Injection \textbf{(SAPI)} converts task instructions and IMU/depth readings into multimodal prompts for low-level guidance. (b) Temporal-Diversity Frame Selection \textbf{(TDFS)} incorporates only visually distinct frames to provide informative observations. (c) Memory-Augmented Success Verification \textbf{(MASV)} stores visual-semantic cues from successful terminations and cross-checks current observations to determine task completion. These inputs are fused by the LLM to predict waypoint features that guide UAV motion reliably.}
  \label{figs:pipeline}
\end{figure}

As illustrated in Fig.~\ref{figs:pipeline}, STEMFly augments a base vision-and-language navigation backbone with three complementary modules. At each navigation step, \textbf{SAPI} converts onboard depth and IMU readings into structured language prompts, providing the model with sensor-grounded environmental context that complements raw visual observations. Concurrently, \textbf{TDFS} selects a diversity-aware subset of historical frames as the agent's temporal context, ensuring that the observation window captures informative viewpoint transitions rather than redundant consecutive images. When the agent approaches a candidate stopping point, \textbf{MASV} retrieves representative frames from an episodic memory of previously successful trajectories to cross-verify the termination decision before a stop signal is issued. The enriched inputs from SAPI and TDFS are jointly fed into the backbone for waypoint prediction, while MASV operates as a post-hoc verifier that gates the final termination signal. Together, these three modules address contextual grounding across modality, time, and accumulated experience within a single unified framework.

\subsection{Sensor-Augmented prompt injection}
% \begin{figure}
%   \centering
%   \includegraphics[width=\linewidth]
%   {figs/multisensor}
%     \caption{\textbf{Operating principle of SAPI.} IMU readings are converted into height guidance by computing the altitude delta $\Delta = h_{curr} - h_{start}$ and comparing it against the predefined safe range $[H_{min}, H_{max}]$, which is then translated into a language prompt. Depth images are statistically aggregated into a per-direction obstacle occupancy ratio $R_c$. Directions exceeding the risk threshold are flagged and appended to the prompt as collision warnings.}
%   \label{figs:multisensor}
% \end{figure}

To compensate for the perceptual limitations of RGB-only visual inputs, SAPI incorporates depth and IMU signals as complementary sensing modalities.
% , as drawn in Fig.~\ref{figs:multisensor}. 
These are handled by two dedicated submodules: a Depth-Based Obstacle Avoidance submodule and an IMU Height Guidance submodule, each converting raw sensor readings into structured language prompts directly consumable by the navigation model. Both submodules operate in a training-free manner, requiring no architectural modification or additional fine-tuning to the base navigation model. At each timestep $t$, the outputs of both submodules are concatenated with the visual observations and task instruction to form the final augmented prompt $P_t$:
\begin{equation}
    P_t = [P_{\text{task}},\ P_{\text{visual}},\ P_{\text{depth}},\ 
    P_{\text{IMU}}]
\end{equation}
where $P_{\text{task}}$ denotes the task instruction, $P_{\text{visual}}$ denotes the visual observation prompt, and $P_{\text{depth}}$, $P_{\text{IMU}}$ are the sensor-derived prompt segments generated by the two submodules respectively. When no hazard is detected, the corresponding segment is left empty, introducing no additional noise to the prompt.

\paragraph{Depth-Based Obstacle Avoidance Submodule.}
At each navigation step, the UAV captures depth images from five onboard cameras, forming the depth observation set $\mathcal{D}_t = \{D_t^{\text{front}},\ D_t^{\text{left}},\ D_t^{\text{right}},\ D_t^{\text{down}},\ D_t^{\text{rear}}\}$. For each view $c \in \mathcal{D}_t$, a binary mask $M_c(u, v)$ is constructed to identify pixels where the depth value falls below a safety threshold $\tau_{\text{dist}}$:
\begin{equation}
    M_c(u, v) = \mathbf{1}\!\left[D_c(u, v) \leq \tau_{\text{dist}}\right]
\end{equation}
The obstacle occupancy ratio $R_c$ for view $c$ is then computed as:
\begin{equation}
    R_c = \frac{1}{H \times W} \sum_{u,v} M_c(u, v)
\end{equation}
This process is applied independently to each of the five camera views. When $R_c$ exceeds a predefined ratio threshold $\tau_{\text{ratio}}$, the corresponding viewing direction is flagged as hazardous, and a warning message is appended to $P_{\text{depth}}$:\textit{``The \{direction\} view has obstacle risk, please avoid.''}
% \begin{quote}
    % \textit{``The \{direction\} view has obstacle risk, please avoid.''}
% \end{quote}
If multiple directions are simultaneously flagged, their respective warnings are concatenated into a single prompt segment. If no direction exceeds the threshold, $P_{\text{depth}}$ remains empty. This rule-based conversion integrates depth information into the navigation model's input without requiring any training or architectural modification.

\paragraph{IMU Height Guidance Submodule.}
The framework uses the UAV's relative height $h_t$ above its takeoff position for height guidance. Since low-altitude flight commonly encounters dense obstacles such as vegetation and ground-level structures, we constrain the UAV to operate within a predefined safe altitude range $[H_{\min}, H_{\max}]$, where $H_{\min}$ and $H_{\max}$ are fixed hyperparameters set prior to deployment. At each timestep, the submodule evaluates $h_t$ against this range and generates a corresponding height guidance prompt $P_{\text{IMU}}$:
\begin{equation}
P_{\text{IMU}} =
\begin{cases}
\text{``Please ascend to a safe altitude.''}, & \text{if } h_t < H_{\min} \\
\text{``Please descend to a safe altitude.''}, & \text{if } h_t > H_{\max} \\
\varnothing, & \text{otherwise}
\end{cases}
\end{equation}
% This guidance is particularly effective during the takeoff stage, where the UAV must rapidly gain altitude before initiating navigation. By injecting explicit height instructions into the prompt, the submodule enables the navigation model to respond to altitude constraints without any additional training.
% Together, the Depth-Based Obstacle Avoidance submodule and the IMU Height Guidance submodule form a complementary sensing pipeline that substantially reduces collision risk. The former provides spatially fine-grained obstacle warnings derived from dense depth perception, while the latter enforces global altitude safety through lightweight scalar-level reasoning. Their combined output enriches the navigation prompt with multi-modal situational awareness, enabling the UAV to navigate more safely and robustly in complex real-world environments.
% Fundamentally, explicit rule-based sensor injection offers a more efficient paradigm for resolving VLM spatial perception bottlenecks, sidestepping complex implicit cross-modal alignment.
During takeoff, when the UAV must rapidly gain altitude before initiating navigation, explicit height instructions are injected into the prompt, allowing the navigation model to adhere to altitude constraints without additional training. The Depth-Based Obstacle Avoidance and IMU Height Guidance submodules form a complementary sensing pipeline, providing spatially detailed obstacle awareness and global altitude safety to support robust and collision-aware navigation.
The former provides spatially detailed obstacle warnings derived from dense depth perception, while the latter enforces global altitude safety through lightweight scalar-level reasoning. Their combined outputs enrich the navigation prompt with multi-modal situational awareness, allowing the UAV to navigate more safely and robustly in complex real-world environments. 
Fundamentally, explicit rule-based sensor injection offers an efficient paradigm for addressing spatial perception bottlenecks in VLMs, avoiding the need for complex implicit cross-modal alignment. 
The detailed pseudocode of SAPI is presented in Algorithm \ref{alg:sensor_prompt}.

\begin{algorithm}[ht]
\caption{Sensor-Augmented Prompt Injection}
\label{alg:sensor_prompt}
\vspace{1mm} % 稍微给标题留点空间
\begin{minipage}{\linewidth}
\begin{lstlisting}[
    language=Python,
    basicstyle=\ttfamily\fontsize{7.5pt}{8pt}\selectfont,
    backgroundcolor=\color{codebg},
    keywordstyle=\color{blue}\bfseries,
    commentstyle=\color{codegreen},
    stringstyle=\color{orange},
    numbers=left,
    numbersep=8pt, % 增加行号间距防止重叠
    frame=single,
    rulecolor=\color{white},
    breaklines=true,
    showstringspaces=false,
    xleftmargin=15pt, % 给左侧行号留出空间
    escapeinside={(*}{*)}
]
def SAPI_Injection(instruction, stage, delta_p, pos,
                   depths, height_delta, selected_frames, config):
    # height_delta = init_z - cur_z; depths contain five camera views.
    # Encode flight state and assemble the navigation prompt.
    state_prompt = f"Stage: {stage}; Prev_disp: {delta_p}; Pos: {pos}"

    prompt = f"{state_prompt}\n"
    prompt += "History: <his>, <wp>; Current: <image>\n"
    prompt += f"Instruction: {instruction}"

    # Convert sensor cues into obstacle and altitude guidance.
    if config.is_multimodal:
        warning = DepthIMUWarning(depths, height_delta, stage)
        if warning:
            prompt += f"\nNote: {warning}"

    # Attach the selected multi-view image sequence to the prompt.
    return tokenize_and_pack(prompt, selected_frames)
\end{lstlisting}
\end{minipage}
\end{algorithm}

\subsection{Temporal-Diversity frame selection}
% \begin{figure}
%   \centering
%   \includegraphics[width=\linewidth]
%   {figs/history}
%   \caption{\textbf{Operating principle of TDFS.} Given an image sequence, (a) conventional methods populate the history buffer by simply taking the most recent frames in chronological order. (b) TDFS instead filters history frames by minimum patch-wise cosine similarity, admitting only frames with sufficiently low similarity $M_t < \tau$ into $\mathcal{V}_{input}$, thereby reducing temporal redundancy and enriching the observation window for improved long-horizon perception and route planning.}
%   \label{figs:history}    
% \end{figure}
To increase the visual diversity of the agent's temporal context, we propose TDFS.
% , as illustrated in Fig.~\ref{figs:history}. 
The model input $V_{\text{input}}$ consists of the current visual observation $V_t$ and history frame set $\mathcal{H}$:
\begin{equation}
    V_{\text{input}} = \mathcal{H} \cup \{V_t\}
\end{equation}
Conventional approaches populate $\mathcal{H}$ with the most recent $K$ frames, which frequently yields redundant observations when consecutive views are visually similar. TDFS instead selects historical frames based on visual diversity. Specifically, the front-view image at step $t$ is encoded into a patch-level feature representation $F_t \in \mathbb{R}^{N \times d}$, where $N$ denotes the number of patches. The patch-wise cosine similarity between consecutive frames is computed as:
\begin{equation}
    S_i(t) = \frac{F_t^{(i)} \cdot F_{t-1}^{(i)}}
    {\left\|F_t^{(i)}\right\| \cdot \left\|F_{t-1}^{(i)}\right\|}, 
    \quad i \in \{1, \dots, N\}
\end{equation}
The minimum patch-wise similarity $M_t$ is then taken as the diversity indicator:
\begin{equation}
    M_t = \min_{i} \, S_i(t)
\end{equation}
A low value of $M_t$ indicates that at least one image region has changed substantially between steps, signaling that frame $V_{t-1}$ carries information sufficiently distinct from $V_t$. Frame $V_{t-1}$ is therefore admitted into the history bank only when $M_t < \tau$, ensuring $\mathcal{H}$ remains free of redundant observations. The complete input construction is formalized as:
\begin{equation}
    V_{\text{input}} =
    \begin{cases}
        \mathcal{H}_{\text{old}} \cup \{V_{t-1}\} \cup \{V_t\}, 
        & \text{if } M_t < \tau \\[4pt]
        \mathcal{H}_{\text{old}} \cup \{V_t\}, 
        & \text{otherwise}
    \end{cases}
\end{equation}
By prioritizing visually diverse frames, TDFS ensures the model's context window encodes richer spatiotemporal dynamics, leading to more context-aware instruction grounding and improved long-horizon navigation.

\subsection{Memory-Augmented success verification}
% \begin{figure}
%   \centering
%   \includegraphics[width=\linewidth]
%   {figs/memory}
%   \caption{\textbf{Operating principle of MASV.} Upon each successful navigation, the corresponding view is stored in a category-indexed memory bank. When the bank capacity is below $K_{max}$, new frames are appended directly; otherwise, the entry with the lowest Grounding DINO detection confidence is evicted. At inference time, task completion requires dual verification: the first signal is issued by Grounding DINO upon target detection; the second is obtained by computing the maximum cosine similarity $S_{MASV}$ between the current view and category-matched memory frames, which is confirmed only when $S_{MASV}$ exceeds threshold $\theta$.}
%   \label{figs:memory}  
% \end{figure}

During navigation, a UAV naturally accumulates successful trajectory experiences that encode reliable visual patterns around target objects. Leveraging these experiences as episodic memory provides a principled mechanism for verifying termination decisions, directly addressing the false-positive stop problem. To this end, we propose MASV, as illustrated in part C of Fig.~\ref{figs:pipeline}.
Upon receiving a success signal, MASV extracts the corresponding view and organizes it into a structured memory bank $\mathcal{M} = \{(M_j,\ C_j)\}_{j=1}^{|\mathcal{M}|}$ indexed by object category, where $M_j$ denotes the stored view and $C_j$ the associated Grounding DINO detection confidence. When the bank reaches its maximum capacity $K_{\max}$, the entry with the lowest confidence is evicted to maintain memory quality. At inference time, when Grounding DINO issues a success signal, the MASV score is computed as the maximum cosine similarity between the current view $V_t$ and each category-matched memory frame $M_j$ ($\phi(\cdot)$ denotes the visual feature encoder):
\begin{equation}
    S_{\text{MASV}} = \max_{j \in \{1, \ldots, |\mathcal{M}|\}}
    \frac{\phi(V_t) \cdot \phi(M_j)}
    {\left\|\phi(V_t)\right\| \left\|\phi(M_j)\right\|}
\end{equation}
A trajectory is declared successful only when both the Grounding DINO signal fires \textit{and} $S_{\text{MASV}} > \tau_{\text{mem}}$, constituting a dual-verification termination condition. When the memory bank is empty, MASV defaults to the standard policy; empirically, the bank is populated within the first 1--2 successful trajectories, minimizing cold-start impact. By grounding termination decisions in accumulated episodic memory rather than instantaneous observation matching, MASV substantially reduces false-positive stops and improves long-horizon task completion. 

Ultimately, this validates that open-world navigation requires more than instantaneous matching. A dual-verification mechanism via episodic memory is pivotal for suppressing prevalent single-step decision hallucinations and false-positive terminations.

\subsection{Benchmark enhancement}
\begin{figure}[t]
  \centering
  \includegraphics[width=\linewidth,pagebox=cropbox,clip]{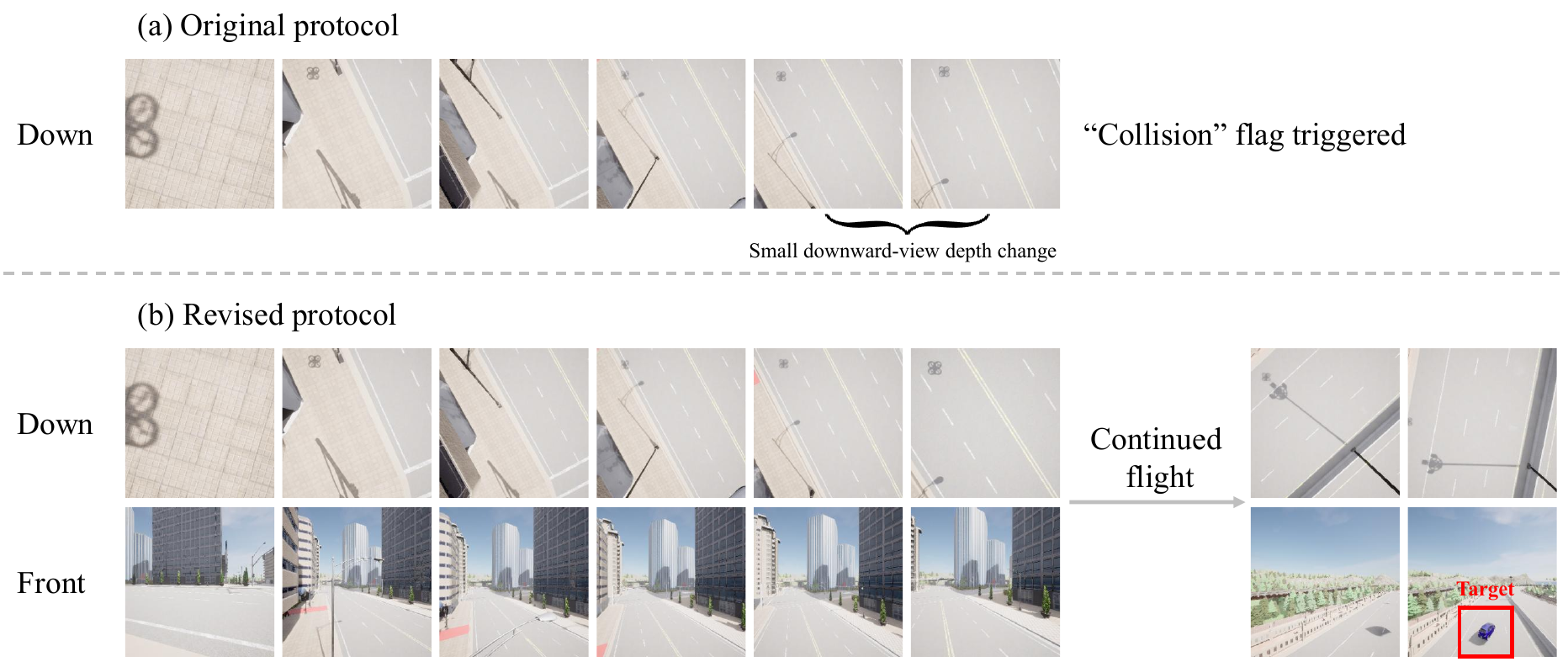}
  \caption{\textbf{Qualitative comparison of evaluation protocols.} (a) A small downward-view depth change triggers the original evaluator's ``collision'' flag. (b) The revised protocol permits continued flight toward the target. The images show RGB observations; the criterion operates on depth changes. Trajectory: 72ed8c87-fc62-4057-9f1d-0ce91813bd3d.}
  \label{fig:protocol_case_main}
\end{figure}

The revised collision detection logic operates on three complementary conditions, any of which constitutes a collision event: (1) a direct collision signal from the simulation environment; (2) the obstacle occupancy ratio $R_c$ of any single view exceeding 10\% at depth below 1 unit; and (3) the simultaneous satisfaction of all five depth views falling below $\tau_{coll}$, targeting the systematic false-positive case identified in the original benchmark where downward depth alone triggered spurious collisions during normal horizontal flight. Condition (3) replaces the original single-view logic and is formalized as:
\begin{equation}
\text{Collision} = \mathbf{1}\!\left[
  S_{\text{sim}} \;\vee\; 
  \max_{c\in\mathcal{C}} R_c > 0.10 \;\vee\; 
  \max_{c\in\mathcal{C}} \Delta D_c < \tau_{\text{coll}}
    \right]
\end{equation}
Notably, the benchmark revision was designed based solely on physical simulation logic and was finalized before any model evaluation was conducted, ensuring that the correction protocol is model-agnostic. In the appendix, we provide a quantitative comparison of collision event frequencies under the original and revised protocols, together with concrete case studies illustrating the false-positive scenarios corrected by this revision.

Figure~\ref{fig:protocol_case_main} illustrates the difference in termination behavior: the original evaluator raises its ``collision'' flag during ongoing flight, whereas the revised protocol allows the UAV to continue toward the target. Additional qualitative examples are provided in Appendix~\ref{appendix:case_studies}.

\section{Experiments}
\subsection{Experimental setup}
\paragraph{Datasets.}
To evaluate the performance in VLN tasks, we utilize the OpenUAV dataset as our primary benchmark. This dataset comprises 12,149 high-quality, human-collected trajectories. For each trajectory, the dataset provides a comprehensive suite of multimodal data, including five-view RGB and depth images (front, left, right, down, and rear), precise UAV coordinates, action spaces per step, and detailed object descriptions. The trajectory lengths predominantly range from 50 to 500 meters. Based on this, we categorize task difficulty by a 250-meter threshold, where paths under 250 meters are classified as 'easy' and those exceeding it as 'difficult'. Featuring diverse targets such as humans, vehicles, and animals, so that the dataset closely replicates real-world environments.
\paragraph{Evaluation Metrics.}
To comprehensively evaluate navigation performance, we employ four standard metrics: Navigation Error (NE), Success Rate (SR), Oracle Success Rate (OSR), and Success weighted by Path Length (SPL). These metrics are firmly established as benchmarks in both indoor and outdoor VLN research, providing a robust and accurate assessment of a method's spatial reasoning and instruction-following capabilities.
\paragraph{Repeated-run evaluation.}
We evaluate STEMFly over three independent runs on both Test Unseen Object and Test Unseen Map under the original and revised protocols. The comparison tables report the mean and standard deviation for STEMFly, while baseline results retain their reported or reproduced point estimates.
\paragraph{Comparison Methods.}
We conduct extensive evaluations on unseen maps and unseen object trajectories to benchmark our proposed method against current approaches:
\begin{itemize}[leftmargin=*, nosep]
    % \item Random Action: A stochastic baseline that samples waypoints uniformly within navigation boundaries, independent of task goals or sensory feedback.
    % \item Fixed Action: A rule-based baseline that maps instructions to deterministic macro-actions via predefined templates, bypassing dynamic environmental observations.
    % \item CMA(Cross-Modal Attention): An attentional sequence-to-sequence mechanism that dynamically identifies the most relevant parts of a natural language instruction at each navigation step and fuses them with visual and action features to predict the optimal next action.
%这地方要引用CMA, Vision-and-language navigation: Interpreting visually-grounded navigation instructions in real environments
    \item TravelUAV: A hierarchical navigation framework that leverages a Multimodal Large Language Model to generate continuous 6-DOF trajectories by fusing multi-view visual inputs, task descriptions, and dynamic assistant guidance to achieve precise aerial object search.
    \item NavFoM~\cite{zhang2025embodied}: A cross-embodiment and cross-task navigation foundation model that employs a unified transformer-based architecture to process multimodal inputs and generate generalized navigation plans across diverse robotic platforms and task horizons.
    \item LongFly: A spatiotemporal context modeling framework for long-horizon UAV VLN that distills fragmented historical observations into compact, structured representations to achieve stable path planning and precise semantic alignment in complex environments. LongFly(BS) is the version without spatiotemporal context integration and can be seen as TravelUAV with Qwen-2.5-3b.
\end{itemize}

\subsection{Experiment Results}
\subsubsection{Results on test unseen object}
\begin{table}[t]
\definecolor{lightblue}{RGB}{230, 240, 255}

\centering
\caption{\textbf{Results on Test Unseen Object.} `*' denotes evaluation under the revised protocol. Other results are reproduced from LongFly~\cite{jiang2025longfly}. STEMFly entries show the mean (upper line) and $\pm$ standard deviation (lower line) over three runs. Results without error bars are from single runs.}
\label{tab:main_UO}

\setlength{\tabcolsep}{3.4pt}
\renewcommand{\arraystretch}{1.3}

% \makebox[\textwidth][c]{
\scalebox{0.7}{
\begin{tabular}{l cccc cccc cccc}
\toprule
\multirow{2}{*}{Method}
& \multicolumn{4}{c}{Full} 
& \multicolumn{4}{c}{Easy} 
& \multicolumn{4}{c}{Hard} \\

\cmidrule(lr){2-5} \cmidrule(lr){6-9} \cmidrule(lr){10-13}

& NE$\downarrow$ & SR(\%)$\uparrow$ & OSR(\%)$\uparrow$ & SPL(\%)$\uparrow$
& NE$\downarrow$ & SR(\%)$\uparrow$ & OSR(\%)$\uparrow$ & SPL(\%)$\uparrow$
& NE$\downarrow$ & SR(\%)$\uparrow$ & OSR(\%)$\uparrow$ & SPL(\%)$\uparrow$ \\

\midrule

% Random Action 
% & 260.14 & 0.16 & 0.16 & 0.16 
% & 174.10 & 0.48 & 0.48 & 0.48 
% & 302.96 & 0.00 & 0.00 & 0.00 \\

% Fixed Action  
% & 212.84 & 3.66 & 9.54 & 2.16 
% & 151.66 & 6.70 & 13.88 & 3.72 
% & 243.29 & 2.14 & 7.38 & 1.38 \\

% CMA      
% & 155.79 & 9.06 & 16.06 & 8.68 
% & 102.92 & 14.83 & 22.49 & 13.90 
% & 182.09 & 6.19 & 12.86 & 6.08 \\

TravelUAV
& 118.11 & 22.42 & 46.90 & 20.51
& 86.12 & 24.40 & 49.28 & 22.03
& 134.03 & 21.43 & 45.71 & 19.75 \\

LongFly(BS)     
& \textbf{96.13} & 23.84 & 37.83 & 20.96
& \textbf{68.06} & 26.37 & 42.28 & 22.16
& \textbf{98.84} & 23.57 & 37.25 & 21.49 \\

NavFoM  
& \underline{108.04} & \underline{29.83} & \underline{47.99} & \textbf{27.20}
& \underline{70.51} & \underline{32.54} & \underline{50.72} & \textbf{29.54}
& 133.01 & \underline{28.03} & \underline{46.18} & \underline{25.64} \\

\rowcolor{lightblue}\textbf{STEMFly} 
& \meanstd{108.86}{1.32} & \meanstd{\textbf{30.31}}{0.40} & \meanstd{\textbf{48.38}}{0.33} & \meanstd{\underline{26.83}}{0.43}
& \meanstd{73.97}{1.68} & \meanstd{\textbf{33.01}}{0.48} & \meanstd{\textbf{50.88}}{0.55} & \meanstd{\underline{28.37}}{0.44}
& \meanstd{\underline{126.22}}{2.61} & \meanstd{\textbf{28.97}}{0.77} & \meanstd{\textbf{47.14}}{0.71} & \meanstd{\textbf{26.05}}{0.80} \\

% \rowcolor{lightblue}\textbf{STEMFly(R2)} 
% & 109.15 & \textbf{33.39} & \textbf{48.81} & \textbf{29.72}
% & 73.08 & \textbf{39.23} & 50.24 & \textbf{34.00}
% & 127.10 & \textbf{30.48} & \textbf{48.10} & \textbf{27.59} \\

\midrule
TravelUAV*
& 80.26 & 36.25 & 60.89 & 31.79
& \textbf{44.52} & \underline{42.11} & \underline{70.33} & \underline{35.92}
& 98.05 & 33.33 & 56.19 & 29.74 \\

LongFly*     
& \textbf{66.74} & \textbf{43.87} & \underline{64.56} & \textbf{38.39}
& 54.84 & 38.01 & 56.84 & 31.36
& \textbf{57.07} & \textbf{50.25} & \textbf{74.16} & \textbf{45.27} \\

\rowcolor{lightblue}\textbf{STEMFly}* 
& \meanstd{\underline{72.67}}{1.59} & \meanstd{\underline{43.03}}{0.49} & \meanstd{\textbf{67.83}}{1.21} & \meanstd{\underline{37.90}}{0.21}
& \meanstd{\underline{47.22}}{5.02} & \meanstd{\textbf{48.17}}{1.81} & \meanstd{\textbf{71.61}}{1.99} & \meanstd{\textbf{41.13}}{1.72}
& \meanstd{\underline{85.34}}{2.01} & \meanstd{\underline{40.48}}{1.33} & \meanstd{\underline{65.95}}{1.67} & \meanstd{\underline{36.30}}{1.04} \\

\bottomrule
\end{tabular}
}

\end{table}

%介绍未修正评测方法在UO的效果
\paragraph{Results on Original Benchmark.}
The evaluation results are summarized in Table~\ref{tab:main_UO}. To isolate the contribution of architectural design from backbone capacity, we first compare STEMFly against LongFly(BS)---a strong baseline that adopts the substantially more capable Qwen-2.5-3B backbone while retaining no dedicated spatiotemporal or memory modules. Despite operating on the considerably weaker LLaVA-1.5-7B backbone, STEMFly achieves an SR of 30.31\% against LongFly(BS)'s 23.84\%, a margin of \textbf{+6.47\%}. In contrast, upgrading the backbone alone from LLaVA-1.5-7B (TravelUAV, 22.42\%) to Qwen-2.5-3B (LongFly(BS), 23.84\%) yields only +1.42\%. This controlled comparison directly demonstrates that modular contextual grounding constitutes a more effective performance axis than backbone scaling, and that STEMFly's gains are attributable to its architectural design rather than model capacity.
Compared to the direct baseline TravelUAV, STEMFly achieves comprehensive performance gains, with improvements of 7.89\% in SR and 1.48\% in OSR, alongside a reduction of 9.25\,m in NE---confirming that holistic contextual grounding yields consistent gains across both path quality and termination precision. Compared with NavFoM's reported results, STEMFly achieves higher mean SR and OSR by 0.48 and 0.39 percentage points, respectively. NavFoM retains a lower NE and a higher SPL on the Full split.
Regarding the full LongFly model, we note that it combines both an upgraded backbone (Qwen-2.5-3B) \emph{and} dedicated spatiotemporal compression modules, making a direct comparison conflate two independent factors. STEMFly's competitive performance relative to LongFly under this compound advantage further underscores the efficacy of our approach, though we refrain from claiming superiority given the backbone disparity.
\paragraph{Results under the Revised Protocol.}
We further evaluate \textbf{STEMFly} under the corrected benchmark protocol, with results reported in Table~\ref{tab:main_UO}. Under this more rigorous evaluation, our framework yields substantial and consistent gains across all primary metrics: 6.78\% in SR, 6.94\% in OSR, and 6.11\% in SPL, accompanied by a NE reduction of 7.59\,m---indicating that the original evaluation criterion had suppressed the measurable benefit of reliable termination modeling, which our corrected protocol now faithfully captures. Notably, STEMFly achieves performance comparable to LongFly equipped with the Qwen-2.5-3B backbone, despite being built upon the considerably weaker LLaVA-1.5-7B. This result suggests that our proposed multi-modal augmentation and episodic memory strategies effectively compensate for backbone limitations, providing gains that are orthogonal to model scaling.

%介绍未修正评测方法在UM的效果
\subsubsection{Results on test unseen map}
\begin{table}[t]
\definecolor{lightblue}{RGB}{230, 240, 255}
\centering
\caption{\textbf{Results on Test Unseen Map.} `*' denotes evaluation under the revised protocol. Other results are reproduced from LongFly~\cite{jiang2025longfly}.}
\label{tab:main_UM}

\setlength{\tabcolsep}{3.4pt}
\renewcommand{\arraystretch}{1.3}

\makebox[\textwidth][c]{
\scalebox{0.7}{
\begin{tabular}{l cccc cccc cccc}
\toprule
\multirow{2}{*}{Method}
& \multicolumn{4}{c}{Full} 
& \multicolumn{4}{c}{Easy} 
& \multicolumn{4}{c}{Hard} \\

\cmidrule(lr){2-5} \cmidrule(lr){6-9} \cmidrule(lr){10-13}
& NE$\downarrow$ & SR(\%)$\uparrow$ & OSR(\%)$\uparrow$ & SPL(\%)$\uparrow$
& NE$\downarrow$ & SR(\%)$\uparrow$ & OSR(\%)$\uparrow$ & SPL(\%)$\uparrow$
& NE$\downarrow$ & SR(\%)$\uparrow$ & OSR(\%)$\uparrow$ & SPL(\%)$\uparrow$ \\
\midrule

% Random Action 
% & 202.98 & 0.00 & 0.00 & 0.00 
% & 158.46 & 0.00 & 0.00 & 0.00 
% & 265.88 & 0.00 & 0.00 & 0.00 \\

% Fixed Action  
% & 180.47 & 0.52 & 2.61 & 0.39 
% & 132.89 & 0.89 & 4.28 & 0.67 
% & 247.72 & 0.00 & 0.25 & 0.00 \\

% CMA      
% & 141.68 & 2.30 & 10.02 & 2.16 
% & 102.29 & 3.57 & 14.26 & 3.33 
% & 197.35 & 0.50 & 4.03 & 0.50 \\

TravelUAV
& 138.80 & 4.18 & \underline{20.77} & 3.84
& 102.94 & 4.63 & \underline{22.82} & 4.24
& 189.46 & 3.53 & \textbf{17.88} & 3.28 \\

NavFoM  
& \underline{125.10} & 6.30 & 18.95 & 5.68
& 102.41 & 6.77 & 20.07 & 6.04
& \underline{170.58} & \underline{5.36} & 15.71 & \underline{4.97} \\

LongFly(BS)     
& \textbf{112.61} & \textbf{7.52} & \textbf{20.98} & \textbf{6.38}
& \textbf{79.97} & \textbf{10.40} & \textbf{25.91} & \textbf{8.66}
& \textbf{156.24} & 3.66 & 14.39 & 3.32 \\

\rowcolor{lightblue}\textbf{STEMFly} 
& \meanstd{133.31}{4.51} & \meanstd{\underline{6.82}}{0.64} & \meanstd{19.17}{1.25} & \meanstd{\underline{5.98}}{0.66}
& \meanstd{\underline{100.38}}{4.50} & \meanstd{\underline{7.37}}{0.63} & \meanstd{21.27}{1.96} & \meanstd{\underline{6.28}}{0.67}
& \meanstd{179.85}{5.12} & \meanstd{\textbf{6.05}}{0.67} & \meanstd{\underline{16.20}}{0.38} & \meanstd{\textbf{5.54}}{0.65} \\

\midrule

TravelUAV*
& 108.45 & 9.29 & \underline{32.36} & 7.93
& 80.95 & 10.52 & \underline{37.08} & 8.84
& \underline{147.33} & 7.56 & \underline{25.69} & 6.65 \\

LongFly*    
& \underline{108.32} & \textbf{11.27} & 30.27 & \textbf{9.32}
& \underline{78.56} & \textbf{12.96} & 34.31 & \textbf{10.32}
& 148.10 & \textbf{9.02} & 24.88 & \textbf{7.98} \\

\rowcolor{lightblue}\textbf{STEMFly*} 
& \meanstd{\textbf{100.58}}{3.42} & \meanstd{\underline{9.85}}{0.34} & \meanstd{\textbf{37.06}}{0.91} & \meanstd{\underline{8.62}}{0.34}
& \meanstd{\textbf{75.53}}{1.84} & \meanstd{\underline{10.99}}{0.84} & \meanstd{\textbf{41.77}}{0.27} & \meanstd{\underline{9.41}}{0.75}
& \meanstd{\textbf{135.98}}{5.92} & \meanstd{\underline{8.23}}{0.38} & \meanstd{\textbf{30.39}}{1.96} & \meanstd{\underline{7.50}}{0.28} \\
\bottomrule
\end{tabular}
}}

\end{table}

\paragraph{Results on Original Benchmark.} 
As shown in Table~\ref{tab:main_UM}, STEMFly outperforms TravelUAV on SR and SPL by \textbf{2.64\%} and \textbf{2.14\%}, respectively, and further surpasses NavFoM on both metrics. On the Full Test Unseen Map split, STEMFly achieves an SR of $6.82 \pm 0.64$\% under the original protocol and $9.85 \pm 0.34$\% under the revised protocol. These repeated runs quantify the variability of STEMFly, while comparisons with other methods use their reported point estimates. The original-protocol mean SR remains below LongFly(BS)'s 7.52\%. Here, TravelUAV$^\dagger$ denotes our reproduction using the authors' code updated after acceptance; it yields an SR of 4.70\%, compared with the 4.18\% reported in their paper. This code update explains the discrepancy with the published result. Under equal reproduction conditions, STEMFly surpasses TravelUAV$^\dagger$ across all metrics (see Appendix~\ref{appendix:unseen}).
\paragraph{Results under the Revised Protocol.} 
Under the corrected evaluation protocol, STEMFly consistently outperforms TravelUAV across all metrics on all three splits (Full, Easy, and Hard). Most notably, STEMFly achieves the highest OSR of 37.06\% and the lowest NE of 100.58\,m on the Full split, with the OSR improvement over TravelUAV (+4.70\%) directly corroborating the effectiveness of MASV in reducing false-positive terminations. Despite the generation gap between LLaVA-1.5-7B and the Qwen-2.5-3B backbone used by LongFly, STEMFly surpasses LongFly on both NE and OSR, and remains competitive on SR and SPL, further reinforcing that STEMFly's gains are attributable to architectural modules rather than base model capacity.
\subsection{Ablation study}
\begin{table}[t]
\definecolor{lightblue}{RGB}{230, 240, 255}
\definecolor{lightyellow}{RGB}{255, 250, 230}
\definecolor{lightgreen}{RGB}{230, 245, 230}
\centering
\caption{\textbf{Module ablation study.} `*' denotes evaluation under the revised protocol.}
\label{tab:abalation_module}

% \makebox[\textwidth][c]{
\scalebox{0.7}{
\setlength{\tabcolsep}{3.4pt}
\renewcommand{\arraystretch}{1.3}

\begin{tabular}{l cccc cccc cccc}
\toprule
\multirow{2}{*}{Method}
& \multicolumn{4}{c}{Full} 
& \multicolumn{4}{c}{Easy} 
& \multicolumn{4}{c}{Hard} \\

\cmidrule(lr){2-5} \cmidrule(lr){6-9} \cmidrule(lr){10-13}

& NE$\downarrow$ & SR(\%)$\uparrow$ & OSR(\%)$\uparrow$ & SPL(\%)$\uparrow$
& NE$\downarrow$ & SR(\%)$\uparrow$ & OSR(\%)$\uparrow$ & SPL(\%)$\uparrow$
& NE$\downarrow$ & SR(\%)$\uparrow$ & OSR(\%)$\uparrow$ & SPL(\%)$\uparrow$ \\

\midrule
TravelUAV*
& 80.26 & 36.25 & 60.89 & 31.79 
& 44.52 & 42.11 & 70.33 & 35.92 
& 98.05 & 33.33 & 56.19 & 29.74 \\

\rowcolor{lightgreen}w/ SAPI* 
& 82.28 & 38.16 & 61.84 & 33.26
& 48.05 & 43.06 & 69.38 & 37.03
& 99.31 & 35.71 & 58.10 & 31.38 \\

\rowcolor{lightgreen}w/ TDFS* 
& 81.24 & 38.79 & 62.48 & 33.80
& 48.72 & 41.63 & 68.90 & 35.39
& 97.42 & 37.38 & 59.29 & 33.01 \\

\rowcolor{lightgreen}w/ MASV* 
& 80.99 & 38.79 & 62.64 & 34.01
& 46.31 & 42.58 & 70.81 & 36.98
& 98.25 & 36.90 & 58.57 & 32.53 \\

\rowcolor{lightyellow}w/o SAPI* 
& 80.04 & 40.06 & 63.91 & 35.31
& 47.88 & 41.15 & 68.90 & 35.49
& 96.04 & 39.52 & 61.43 & 35.23 \\

\rowcolor{lightyellow}w/o TDFS*
& 74.32 & 41.18 & 64.55 & 36.57
& \textbf{43.53} & 45.45 & \textbf{72.25} & 40.20
& 89.64 & 39.05 & 60.71 & 34.76 \\

\rowcolor{lightyellow}w/o MASV*
& 74.61 & 39.75 & 65.02 & 35.10
& 45.27 & 43.06 & 71.29 & 37.23
& 89.21 & 38.10 & 61.90 & 34.04\\

\rowcolor{lightblue}\textbf{STEMFly*} 
& \meanstd{\textbf{72.67}}{1.59} & \meanstd{\textbf{43.03}}{0.49} & \meanstd{\textbf{67.83}}{1.21} & \meanstd{\textbf{37.90}}{0.21}
& \meanstd{47.22}{5.02} & \meanstd{\textbf{48.17}}{1.81} & \meanstd{71.61}{1.99} & \meanstd{\textbf{41.13}}{1.72}
& \meanstd{\textbf{85.34}}{2.01} & \meanstd{\textbf{40.48}}{1.33} & \meanstd{\textbf{65.95}}{1.67} & \meanstd{\textbf{36.30}}{1.04} \\
\bottomrule
\end{tabular}
}
\end{table}

Table~\ref{tab:abalation_module} presents a comprehensive ablation study examining both individual module contributions and their synergistic interactions. When each module is integrated independently into TravelUAV*, SAPI, TDFS, and MASV individually yield SR improvements of \textbf{1.91\%}, \textbf{2.54\%}, and \textbf{2.54\%}, respectively, confirming that each module addresses a distinct and complementary performance bottleneck. The in-system perspective---obtained by removing each module from the full STEMFly*---further reveals their contextual contributions: MASV delivers the largest SR gain (\textbf{+3.28\%}), followed by SAPI (\textbf{+2.97\%}) and TDFS (\textbf{+1.85\%}). 

Of particular note is TDFS's contribution profile. In isolation, TDFS achieves SR gains comparable to MASV (+2.54\% vs.\ +2.54\%), yet its in-system contribution is relatively lower (+1.85\% vs.\ +3.28\% for MASV). We attribute this gap to a train-inference distribution shift: the backbone navigation model is fine-tuned exclusively on single-frame inputs, and TDFS's dynamic extension of the context window to multiple diverse historical frames moves the input distribution away from the training regime. This mismatch constrains TDFS's marginal contribution within a jointly optimized system, independent of any functional overlap with SAPI or MASV---a hypothesis supported by the fact that removing TDFS from the full system reduces SR on all three splits. Critically, we strategically accept this as the cost of plug-and-play deployability: by forgoing multi-frame fine-tuning, TDFS can be seamlessly integrated into any existing UAV-VLN architecture without retraining. We anticipate that targeted multi-frame fine-tuning would substantially increase TDFS's in-system contribution, which we leave as a promising direction for future work.
 
The plug-and-play nature of all three STEMFly modules enables immediate deployment on any existing UAV-VLN backbone without architectural modification or additional fine-tuning. This deployment flexibility, combined with the SR gains observed on the Full split across the evaluated module configurations, establishes modular contextual grounding as a practical and backbone-agnostic improvement paradigm for real-world UAV navigation.

\section{Conclusion}
% We presented STEMFly, a unified UAV-VLN framework that addresses modality impoverishment, temporal redundancy, and absent episodic verification through three complementary modules: SAPI, TDFS, and MASV.

% We further identified and rectified a systematic collision detection flaw in the OpenUAV benchmark, releasing a corrected evaluation protocol to facilitate fair community-wide comparison.
    
% Experiments on both benchmarks demonstrate that STEMFly consistently outperforms same-generation baselines, with controlled comparisons against LongFly(BS) confirming that our gains are attributable to architectural design rather than backbone capacity — establishing an improvement axis orthogonal to model scaling.
We presented STEMFly, a unified UAV-VLN framework that enhances long-horizon navigation by fusing multimodal features, reducing temporal redundancy, and incorporating self-verification to ensure decision reliability. We also corrected a systematic collision-detection flaw in the OpenUAV benchmark, releasing a revised evaluation protocol for fair comparison. Experiments show that STEMFly consistently outperforms strong baselines, and controlled comparisons confirm that these gains stem from architectural innovations rather than increased backbone capacity, establishing an improvement direction orthogonal to model scaling.

\section*{Acknowledgements}
This work was supported in part by the China Postdoctoral Science Foundation (Grant No.~2026M794775), the Beijing Natural Science Foundation (Grant No.~4262074), the Shenzhen Science and Technology Program (Grant No.~KQTD20251201091717003), the Guangdong Provincial Key Laboratory of Artificial General Intelligence and Large Models (Grant No.~2026B1212010005), the National Natural Science Foundation of China (Grant No.~62536003), and the Major Key Project of Pengcheng Laboratory (Grant No.~PCL2025A14).
The authors declare no competing interests.

\bibliographystyle{plainnat}
\bibliography{refs}
%%%%%%%%%%%%%%%%%%%%%%%%%%%%%%%%%%%%%%%%%%%%%%%%%%%%%%%%%%%%

\clearpage
\appendix
\raggedbottom

\section{Limitations}
\label{appendix:limitations}
While STEMFly demonstrates superior performance, we identify the following limitations that warrant future exploration:

\paragraph{Sim-to-Real Gap and Stochastic Noise.} 
Our evaluations are conducted within high-fidelity AirSim environments. However, transitioning to real-world deployment presents a significant domain gap, including stochastic environmental disturbances (e.g., wind gusts) and sensor-level noise. Future efforts will focus on fine-tuning STEMFly via domain randomization and conducting field tests on physical UAV platforms to validate its robustness in unconstrained outdoor settings.

\paragraph{Trade-off Between Modularity and Global Alignment.} 
STEMFly is designed as a modular, training-free framework, ensuring it is "plug-and-play" and backbone-agnostic. While this modularity significantly reduces the computational burden by avoiding expensive re-training, it may introduce a trade-off: a potential lack of deep, end-to-end task-specific alignment between the LLM and the sensor-grounding modules. Exploring light-weight parameter-efficient fine-tuning (e.g., LoRA) to further bridge the gap between general-purpose reasoning and specialized UAV control signals represents a promising direction.

\paragraph{Hardware-Specific Energy Optimization.} 
Although our benchmarks on the NVIDIA A100 show a small incremental memory footprint, energy consumption on edge-computing devices (e.g., NVIDIA Jetson series) remains to be fully explored. Given that UAV missions are strictly battery-constrained, further optimizations such as INT8/FP16 quantization or structural pruning for the 7B backbone are essential for long-endurance autonomous flight.

\section{Implementation Details and Hyperparameters}
\label{appendix:hyperparameters}
All experiments are conducted on an NVIDIA A100-PCIE-40GB GPU. For each target object, we set the image sampling interval to 4 steps and the maximum memory capacity to 5 frames. To ensure reproducibility and fairness, key hyperparameters are configured based on empirical validation or the original benchmark's defaults: 
(1) \textbf{Memory matching threshold}: 0.4 (determined via training set averages); 
(2) \textbf{History block grid size}: $4 \times 4$ (to maintain consistency with visual encoding); 
(3) \textbf{History similarity threshold}: 0.80; 
(4) \textbf{Relative altitude constraints}: $[H_{\min}, H_{\max}] = [10, 15]$ meters above the takeoff position (tailored to typical obstacle heights in the dataset); 
(5) \textbf{Depth warning threshold}: 5 meters (aligned with the maximum step displacement);
(6)\textbf {Maximum memory capacity}: 5 frames (designed to accommodate approximately three successful trajectories, typically yielding 1--2 informative images each). All other hyperparameters follow the original implementations to guarantee a fair comparison. With a single A100(40GB), it commonly takes 48 hours to evaluate the test unseen object split under the revised protocol and 36 hours under the original protocol. When it comes to the test unseen map split, the numbers are 18 hours and 60 hours respectively.

\clearpage
\subsection{Hyperparameter Sensitivity}
\label{appendix:hyperparameter_sensitivity}
Tables~\ref{tab:TDFS_ABA}--\ref{tab:Depth_ABA} summarize sensitivity to the total number of TDFS input frames, MASV memory capacity, relative altitude bounds, and the depth warning threshold. All results use the revised protocol on Test Unseen Object. Each analysis varies one hyperparameter while holding the others at their default values; the default configuration is highlighted in blue.

\begin{table}[H]
% Source: STEMFLY_statistics (1).xlsx, Sheet1, rows 31,32,33,34, columns A:M.
\definecolor{lightblue}{RGB}{230, 240, 255}
\centering
\caption{\textbf{Sensitivity to the total number of input frames in TDFS.} $K$ counts the selected historical frames and the current frame. Results use the revised protocol on Test Unseen Object. The default setting is highlighted in blue.}
\label{tab:TDFS_ABA}

\setlength{\tabcolsep}{3.4pt}
\renewcommand{\arraystretch}{1.3}
\scalebox{0.7}{%
\begin{tabular}{l cccc cccc cccc}
\toprule
\multirow{2}{*}{Frames $K$}
& \multicolumn{4}{c}{Full}
& \multicolumn{4}{c}{Easy}
& \multicolumn{4}{c}{Hard} \\
\cmidrule(lr){2-5} \cmidrule(lr){6-9} \cmidrule(lr){10-13}
& NE$\downarrow$ & SR(\%)$\uparrow$ & OSR(\%)$\uparrow$ & SPL(\%)$\uparrow$
& NE$\downarrow$ & SR(\%)$\uparrow$ & OSR(\%)$\uparrow$ & SPL(\%)$\uparrow$
& NE$\downarrow$ & SR(\%)$\uparrow$ & OSR(\%)$\uparrow$ & SPL(\%)$\uparrow$ \\
\midrule
1
& 82.16 & 41.02 & 62.32 & 36.02
& 53.16 & 46.89 & 68.42 & 40.17
& 96.59 & 38.10 & 59.29 & 33.95 \\

2
& 76.46 & 41.02 & \underline{65.66} & 35.95
& 52.75 & 46.89 & 69.38 & 39.84
& 88.26 & 38.10 & \underline{63.81} & 34.01 \\

\rowcolor{lightblue}
4
& \meanstd{\underline{72.67}}{1.59} & \meanstd{\textbf{43.03}}{0.49} & \meanstd{\textbf{67.83}}{1.21} & \meanstd{\textbf{37.90}}{0.21}
& \meanstd{\underline{47.22}}{5.02} & \meanstd{\textbf{48.17}}{1.81} & \meanstd{\textbf{71.61}}{1.99} & \meanstd{\textbf{41.13}}{1.72}
& \meanstd{\textbf{85.34}}{2.01} & \meanstd{\textbf{40.48}}{1.33} & \meanstd{\textbf{65.95}}{1.67} & \meanstd{\textbf{36.30}}{1.04} \\

8
& \textbf{72.01} & \underline{41.65} & 65.34 & \underline{36.61}
& \textbf{44.83} & \underline{47.37} & \underline{69.86} & \underline{40.35}
& \underline{85.53} & \underline{38.81} & 63.10 & \underline{34.75} \\

\bottomrule
\end{tabular}
}
\end{table}

\begin{table}[H]
% Source: STEMFLY_statistics (1).xlsx, Sheet1, rows 38,39,40, columns A:M.
\definecolor{lightblue}{RGB}{230, 240, 255}
\centering
\caption{\textbf{Sensitivity to the memory capacity in MASV.} The capacity is measured in frames. Results use the revised protocol on Test Unseen Object. The default setting is highlighted in blue.}
\label{tab:MASV_ABA}

\setlength{\tabcolsep}{3.4pt}
\renewcommand{\arraystretch}{1.3}
\scalebox{0.7}{%
\begin{tabular}{l cccc cccc cccc}
\toprule
\multirow{2}{*}{$K_{\max}$}
& \multicolumn{4}{c}{Full}
& \multicolumn{4}{c}{Easy}
& \multicolumn{4}{c}{Hard} \\
\cmidrule(lr){2-5} \cmidrule(lr){6-9} \cmidrule(lr){10-13}
& NE$\downarrow$ & SR(\%)$\uparrow$ & OSR(\%)$\uparrow$ & SPL(\%)$\uparrow$
& NE$\downarrow$ & SR(\%)$\uparrow$ & OSR(\%)$\uparrow$ & SPL(\%)$\uparrow$
& NE$\downarrow$ & SR(\%)$\uparrow$ & OSR(\%)$\uparrow$ & SPL(\%)$\uparrow$ \\
\midrule
3
& \underline{76.38} & \underline{41.49} & 65.18 & \underline{36.49}
& \underline{48.36} & \textbf{50.72} & \underline{71.77} & \textbf{43.75}
& \underline{90.32} & \underline{36.90} & 61.90 & \underline{32.87} \\

\rowcolor{lightblue}
5
& \meanstd{\textbf{72.67}}{1.59} & \meanstd{\textbf{43.03}}{0.49} & \meanstd{\textbf{67.83}}{1.21} & \meanstd{\textbf{37.90}}{0.21}
& \meanstd{\textbf{47.22}}{5.02} & \meanstd{48.17}{1.81} & \meanstd{71.61}{1.99} & \meanstd{41.13}{1.72}
& \meanstd{\textbf{85.34}}{2.01} & \meanstd{\textbf{40.48}}{1.33} & \meanstd{\textbf{65.95}}{1.67} & \meanstd{\textbf{36.30}}{1.04} \\

7
& 78.68 & 40.22 & \underline{66.14} & 35.29
& 51.67 & \underline{49.28} & \textbf{73.21} & \underline{42.30}
& 92.12 & 35.71 & \underline{62.62} & 31.80 \\

\bottomrule
\end{tabular}
}
\end{table}

\begin{table}[H]
% Source: STEMFLY_statistics (1).xlsx, Sheet1, rows 48,49,50, columns A:M.
\definecolor{lightblue}{RGB}{230, 240, 255}
\centering
\caption{\textbf{Sensitivity to the relative altitude bounds.} Results use the revised protocol on Test Unseen Object. The default setting is highlighted in blue.}
\label{tab:Altitude_ABA}

\setlength{\tabcolsep}{3.4pt}
\renewcommand{\arraystretch}{1.3}
\scalebox{0.7}{%
\begin{tabular}{l cccc cccc cccc}
\toprule
\multirow{2}{*}{Altitude (m)}
& \multicolumn{4}{c}{Full}
& \multicolumn{4}{c}{Easy}
& \multicolumn{4}{c}{Hard} \\
\cmidrule(lr){2-5} \cmidrule(lr){6-9} \cmidrule(lr){10-13}
& NE$\downarrow$ & SR(\%)$\uparrow$ & OSR(\%)$\uparrow$ & SPL(\%)$\uparrow$
& NE$\downarrow$ & SR(\%)$\uparrow$ & OSR(\%)$\uparrow$ & SPL(\%)$\uparrow$
& NE$\downarrow$ & SR(\%)$\uparrow$ & OSR(\%)$\uparrow$ & SPL(\%)$\uparrow$ \\
\midrule
$[5,10]$
& \underline{73.91} & \underline{42.45} & 66.93 & 37.46
& \textbf{46.78} & \underline{48.33} & 70.81 & \underline{41.25}
& 87.42 & \underline{39.52} & \underline{65.00} & 35.57 \\

\rowcolor{lightblue}
$[10,15]$
& \meanstd{\textbf{72.67}}{1.59} & \meanstd{\textbf{43.03}}{0.49} & \meanstd{\textbf{67.83}}{1.21} & \meanstd{\underline{37.90}}{0.21}
& \meanstd{\underline{47.22}}{5.02} & \meanstd{48.17}{1.81} & \meanstd{\textbf{71.61}}{1.99} & \meanstd{41.13}{1.72}
& \meanstd{\textbf{85.34}}{2.01} & \meanstd{\textbf{40.48}}{1.33} & \meanstd{\textbf{65.95}}{1.67} & \meanstd{\textbf{36.30}}{1.04} \\

$[15,20]$
& 74.78 & 42.29 & \underline{67.73} & \textbf{38.14}
& 49.52 & \textbf{49.28} & \underline{71.29} & \textbf{41.99}
& \underline{87.35} & 38.81 & \textbf{65.95} & \underline{36.23} \\

\bottomrule
\end{tabular}
}
\end{table}

\begin{table}[H]
% Source: STEMFLY_statistics (1).xlsx, Sheet1, rows 54,55,56, columns A:M.
\definecolor{lightblue}{RGB}{230, 240, 255}
\centering
\caption{\textbf{Sensitivity to the depth warning threshold.} Results use the revised protocol on Test Unseen Object. The default setting is highlighted in blue.}
\label{tab:Depth_ABA}

\setlength{\tabcolsep}{3.4pt}
\renewcommand{\arraystretch}{1.3}
\scalebox{0.7}{%
\begin{tabular}{l cccc cccc cccc}
\toprule
\multirow{2}{*}{Threshold (m)}
& \multicolumn{4}{c}{Full}
& \multicolumn{4}{c}{Easy}
& \multicolumn{4}{c}{Hard} \\
\cmidrule(lr){2-5} \cmidrule(lr){6-9} \cmidrule(lr){10-13}
& NE$\downarrow$ & SR(\%)$\uparrow$ & OSR(\%)$\uparrow$ & SPL(\%)$\uparrow$
& NE$\downarrow$ & SR(\%)$\uparrow$ & OSR(\%)$\uparrow$ & SPL(\%)$\uparrow$
& NE$\downarrow$ & SR(\%)$\uparrow$ & OSR(\%)$\uparrow$ & SPL(\%)$\uparrow$ \\
\midrule
3
& 74.47 & 41.65 & 66.45 & 36.45
& \textbf{46.79} & 46.41 & 69.86 & 39.39
& 88.25 & \underline{39.29} & \underline{64.76} & \underline{34.99} \\

\rowcolor{lightblue}
5
& \meanstd{\textbf{72.67}}{1.59} & \meanstd{\textbf{43.03}}{0.49} & \meanstd{\textbf{67.83}}{1.21} & \meanstd{\textbf{37.90}}{0.21}
& \meanstd{47.22}{5.02} & \meanstd{\textbf{48.17}}{1.81} & \meanstd{\textbf{71.61}}{1.99} & \meanstd{\textbf{41.13}}{1.72}
& \meanstd{\textbf{85.34}}{2.01} & \meanstd{\textbf{40.48}}{1.33} & \meanstd{\textbf{65.95}}{1.67} & \meanstd{\textbf{36.30}}{1.04} \\

7
& \underline{73.16} & \underline{41.81} & \underline{66.61} & \underline{36.72}
& \underline{46.86} & \underline{47.37} & \underline{71.29} & \underline{40.51}
& \underline{86.24} & 39.05 & 64.29 & 34.83 \\

\bottomrule
\end{tabular}
}
\end{table}

\clearpage

\section{GPU Memory Consumption}
\label{appendix:efficiency}

Table \ref{tab:vram_analysis} details the VRAM footprint. While the base LLaVA-1.5-7B requires $\sim$18.8 GB for initial loading, STEMFly ($K=4$) introduces a negligible increment of only 24 MB ($\sim$0.1\%). Even at $K=16$, VRAM growth is strictly bounded at 72 MB. These results confirm that our modular contextual grounding is a hardware-friendly paradigm for resource-constrained UAVs, providing substantial performance gains without the memory explosion typical of long-sequence multimodal transformers. In a real evaluation, there is another simulator memory consumption of around 2.0 GB. There exists fluctuation between different maps, so a GPU with at least 24 GB is required for reproducing our work, as is the case for our baseline, or 2 GPUs with 20GB may be feasible but not recommended. 

\begin{table}[H]
\definecolor{lightblue}{RGB}{230, 240, 255}
\centering
\caption{\textbf{VRAM Consumption Analysis.} We report the peak Video RAM (VRAM) usage during inference. $\Delta$ VRAM denotes the incremental memory consumption compared to the single-frame baseline ($K=1$).}
\label{tab:vram_analysis}

\scalebox{1.0}{
\setlength{\tabcolsep}{10pt}
\renewcommand{\arraystretch}{1.2}

\begin{tabular}{l ccc}
\toprule
\textbf{Configuration} & \textbf{Base (MB)} & \textbf{Full VRAM (MB)} & \textbf{$\Delta$ VRAM (MB)} \\
\midrule
$K = 1$ (Baseline) & 18854 & 19492 & - \\
\rowcolor{lightblue}$K = 4$ (\textbf{STEMFly}) & 18888 & 19516 & +24 \\
$K = 8$            & 18910 & 19530 & +38 \\
$K = 16$           & 18910 & 19564 & +72 \\
\bottomrule
\end{tabular}
}
\end{table}

\begin{samepage}
\section{Failure Mode Analysis}
\label{appendix:failure}
As illustrated in Fig.~\ref{fig:fail}, we provide a detailed statistical breakdown of trajectory outcomes to analyze the underlying causes of navigation failure. Upon rectifying the systematic benchmark inconsistencies, the Success Rate (SR) increases significantly from 30.7\% to 43.6\%, while the Oracle Success Rate (OSR) rises from 48.5\% to 69.2\%. Crucially, the rate of \textbf{incorrect predictions} is halved (from 5.2\% to 2.4\%), and \textbf{collisions} are substantially reduced from 40.5\% to 22.4\%. These results provide empirical evidence that the corrected evaluation protocol is essential for a truthful assessment of model capability.

\begin{figure}[H]
  \centering
  \includegraphics[width=\linewidth]{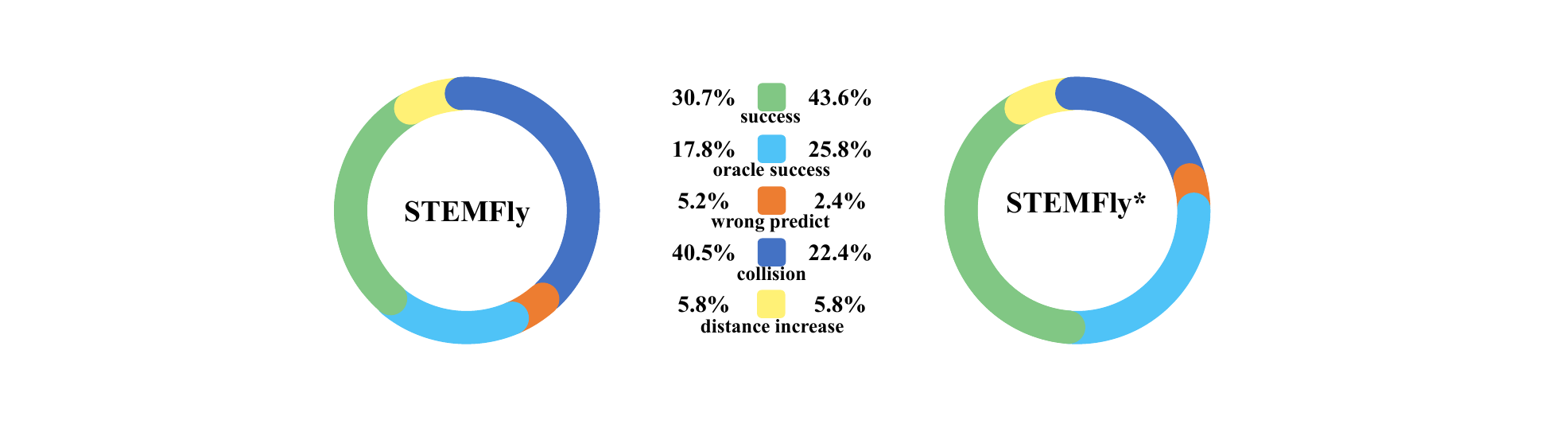}
  \caption{Breakdown of failure reasons across different experimental settings.}
  \label{fig:fail}
\end{figure}
\end{samepage}

\clearpage
\section{Extended Results on Test Unseen Datasets}
\label{appendix:unseen}
We further evaluate STEMFly on the \textit{Test Unseen Map} and \textit{Test Unseen Object} splits.

\begin{samepage}
\paragraph{Test Unseen Map.}
As shown in Table~\ref{tab:main_UM_ALL}, we compare our results against TravelUAV$^\dagger$ (our reproduction using the authors' code updated after acceptance). While TravelUAV$^\dagger$ shows a 0.52\% improvement in SR, it suffers from a significant decline in OSR. In contrast, STEMFly consistently outperforms TravelUAV$^\dagger$ across all metrics in the unseen map setting.
\begin{table}[H]
\definecolor{lightblue}{RGB}{230, 240, 255}
\definecolor{lightyellow}{RGB}{255, 250, 230}
\definecolor{lightgreen}{RGB}{230, 245, 230}
\centering
\caption{\textbf{Results on Test Unseen Map.} `*' denotes evaluation under the revised protocol.`$^\dagger$' denotes our reproduced results, other results are reproduced from LongFly~\cite{jiang2025longfly}.}
\label{tab:main_UM_ALL}

\setlength{\tabcolsep}{3.4pt}
\renewcommand{\arraystretch}{1.3}

\makebox[\textwidth][c]{
\scalebox{0.7}{
\begin{tabular}{l cccc cccc cccc}
\toprule
\multirow{2}{*}{Method}
& \multicolumn{4}{c}{Full} 
& \multicolumn{4}{c}{Easy} 
& \multicolumn{4}{c}{Hard} \\

\cmidrule(lr){2-5} \cmidrule(lr){6-9} \cmidrule(lr){10-13}
& NE$\downarrow$ & SR(\%)$\uparrow$ & OSR(\%)$\uparrow$ & SPL(\%)$\uparrow$
& NE$\downarrow$ & SR(\%)$\uparrow$ & OSR(\%)$\uparrow$ & SPL(\%)$\uparrow$
& NE$\downarrow$ & SR(\%)$\uparrow$ & OSR(\%)$\uparrow$ & SPL(\%)$\uparrow$ \\
\midrule

Random Action 
& 202.98 & 0.00 & 0.00 & 0.00
& 158.46 & 0.00 & 0.00 & 0.00
& 265.88 & 0.00 & 0.00 & 0.00 \\

Fixed Action  
& 180.47 & 0.52 & 2.61 & 0.39
& 132.89 & 0.89 & 4.28 & 0.67
& 247.72 & 0.00 & 0.25 & 0.00 \\

CMA      
& 141.68 & 2.30 & 10.02 & 2.16
& 102.29 & 3.57 & 14.26 & 3.33
& 197.35 & 0.50 & 4.03 & 0.50 \\

\rowcolor{lightgreen}TravelUAV
& 138.80 & 4.18 & \underline{20.77} & 3.84
& 102.94 & 4.63 & \underline{22.82} & 4.24
& 189.46 & 3.53 & \textbf{17.88} & 3.28 \\

\rowcolor{lightgreen}TravelUAV$^\dagger$
& 140.57 & 4.70 & 15.76 & 3.97
& 105.99 & 5.17 & 18.18 & 4.38
& 189.42 & 4.03 & 12.34 & 3.40 \\

\rowcolor{lightgreen}NavFoM  
& \underline{125.10} & 6.30 & 18.95 & 5.68
& 102.41 & 6.77 & 20.07 & 6.04
& \underline{170.58} & \underline{5.36} & 15.71 & \underline{4.97} \\

\rowcolor{lightyellow}LongFly(BS)     
& \textbf{112.61} & \textbf{7.52} & \textbf{20.98} & \textbf{6.38}
& \textbf{79.97} & \textbf{10.40} & \textbf{25.91} & \textbf{8.66}
& \textbf{156.24} & 3.66 & 14.39 & 3.32 \\

\rowcolor{lightblue}\textbf{STEMFly} 
& \meanstd{133.31}{4.51} & \meanstd{\underline{6.82}}{0.64} & \meanstd{19.17}{1.25} & \meanstd{\underline{5.98}}{0.66}
& \meanstd{\underline{100.38}}{4.50} & \meanstd{\underline{7.37}}{0.63} & \meanstd{21.27}{1.96} & \meanstd{\underline{6.28}}{0.67}
& \meanstd{179.85}{5.12} & \meanstd{\textbf{6.05}}{0.67} & \meanstd{\underline{16.20}}{0.38} & \meanstd{\textbf{5.54}}{0.65} \\

\midrule

\rowcolor{lightgreen}TravelUAV*
& 108.45 & 9.29 & \underline{32.36} & 7.93
& 80.95 & 10.52 & \underline{37.08} & 8.84
& \underline{147.33} & 7.56 & \underline{25.69} & 6.65 \\

\rowcolor{lightyellow}LongFly*    
& \underline{108.32} & \textbf{11.27} & 30.27 & \textbf{9.32}
& \underline{78.56} & \textbf{12.96} & 34.31 & \textbf{10.32}
& 148.10 & \textbf{9.02} & 24.88 & \textbf{7.98} \\

\rowcolor{lightblue}\textbf{STEMFly*} 
& \meanstd{\textbf{100.58}}{3.42} & \meanstd{\underline{9.85}}{0.34} & \meanstd{\textbf{37.06}}{0.91} & \meanstd{\underline{8.62}}{0.34}
& \meanstd{\textbf{75.53}}{1.84} & \meanstd{\underline{10.99}}{0.84} & \meanstd{\textbf{41.77}}{0.27} & \meanstd{\underline{9.41}}{0.75}
& \meanstd{\textbf{135.98}}{5.92} & \meanstd{\underline{8.23}}{0.38} & \meanstd{\textbf{30.39}}{1.96} & \meanstd{\underline{7.50}}{0.28} \\
\bottomrule
\end{tabular}
}}

\end{table}

\end{samepage}

\begin{samepage}
\paragraph{Test Unseen Object.}
As shown in Table~\ref{tab:main_UO_ALL}, performance on the unseen object split remains relatively stable, further validating the robust generalization capabilities of our proposed contextual grounding framework.
\begin{table}[H]
\definecolor{lightblue}{RGB}{230, 240, 255}
\definecolor{lightyellow}{RGB}{255, 250, 230}
\definecolor{lightgreen}{RGB}{230, 245, 230}

\centering
\caption{\textbf{Results on Test Unseen Object.} `*' denotes evaluation under the revised protocol.`$^\dagger$' denotes our reproduced results, other results are reproduced from LongFly~\cite{jiang2025longfly}.}
\label{tab:main_UO_ALL}

\setlength{\tabcolsep}{3.4pt}
\renewcommand{\arraystretch}{1.3}

% \makebox[\textwidth][c]{
\scalebox{0.7}{
\begin{tabular}{l cccc cccc cccc}
\toprule
\multirow{2}{*}{Method}
& \multicolumn{4}{c}{Full} 
& \multicolumn{4}{c}{Easy} 
& \multicolumn{4}{c}{Hard} \\

\cmidrule(lr){2-5} \cmidrule(lr){6-9} \cmidrule(lr){10-13}

& NE$\downarrow$ & SR(\%)$\uparrow$ & OSR(\%)$\uparrow$ & SPL(\%)$\uparrow$
& NE$\downarrow$ & SR(\%)$\uparrow$ & OSR(\%)$\uparrow$ & SPL(\%)$\uparrow$
& NE$\downarrow$ & SR(\%)$\uparrow$ & OSR(\%)$\uparrow$ & SPL(\%)$\uparrow$ \\

\midrule

Random Action 
& 260.14 & 0.16 & 0.16 & 0.16
& 174.10 & 0.48 & 0.48 & 0.48
& 302.96 & 0.00 & 0.00 & 0.00 \\

Fixed Action  
& 212.84 & 3.66 & 9.54 & 2.16
& 151.66 & 6.70 & 13.88 & 3.72
& 243.29 & 2.14 & 7.38 & 1.38 \\

CMA      
& 155.79 & 9.06 & 16.06 & 8.68
& 102.92 & 14.83 & 22.49 & 13.90
& 182.09 & 6.19 & 12.86 & 6.08 \\

\rowcolor{lightgreen}TravelUAV
& 118.11 & 22.42 & 46.90 & 20.51
& 86.12 & 24.40 & 49.28 & 22.03
& 134.03 & 21.43 & 45.71 & 19.75 \\

\rowcolor{lightgreen}TravelUAV$^\dagger$
& 117.25 & 24.64 & 45.95 & 21.45
& 83.75 & 26.32 & 49.76 & 23.83
& 133.92 & 23.81 & 44.05 & 20.26 \\

\rowcolor{lightgreen}NavFoM  
& \underline{108.04} & \underline{29.83} & \underline{47.99} & \textbf{27.20}
& \underline{70.51} & \underline{32.54} & \underline{50.72} & \textbf{29.54}
& 133.01 & \underline{28.03} & \underline{46.18} & \underline{25.64} \\

\rowcolor{lightyellow}LongFly(BS)     
& \textbf{96.13} & 23.84 & 37.83 & 20.96
& \textbf{68.06} & 26.37 & 42.28 & 22.16
& \textbf{98.84} & 23.57 & 37.25 & 21.49 \\

\rowcolor{lightblue}\textbf{STEMFly} 
& \meanstd{108.86}{1.32} & \meanstd{\textbf{30.31}}{0.40} & \meanstd{\textbf{48.38}}{0.33} & \meanstd{\underline{26.83}}{0.43}
& \meanstd{73.97}{1.68} & \meanstd{\textbf{33.01}}{0.48} & \meanstd{\textbf{50.88}}{0.55} & \meanstd{\underline{28.37}}{0.44}
& \meanstd{\underline{126.22}}{2.61} & \meanstd{\textbf{28.97}}{0.77} & \meanstd{\textbf{47.14}}{0.71} & \meanstd{\textbf{26.05}}{0.80} \\

% \rowcolor{lightblue}\textbf{STEMFly(R2)} 
% & 109.15 & \textbf{33.39} & \textbf{48.81} & \textbf{29.72}
% & 73.08 & \textbf{39.23} & 50.24 & \textbf{34.00}
% & 127.10 & \textbf{30.48} & \textbf{48.10} & \textbf{27.59} \\

\midrule
\rowcolor{lightgreen}TravelUAV*
& 80.26 & 36.25 & 60.89 & 31.79
& \textbf{44.52} & \underline{42.11} & \underline{70.33} & \underline{35.92}
& 98.05 & 33.33 & 56.19 & 29.74 \\

\rowcolor{lightyellow}LongFly*     
& \textbf{66.74} & \textbf{43.87} & \underline{64.56} & \textbf{38.39}
& 54.84 & 38.01 & 56.84 & 31.36
& \textbf{57.07} & \textbf{50.25} & \textbf{74.16} & \textbf{45.27} \\

\rowcolor{lightblue}\textbf{STEMFly}* 
& \meanstd{\underline{72.67}}{1.59} & \meanstd{\underline{43.03}}{0.49} & \meanstd{\textbf{67.83}}{1.21} & \meanstd{\underline{37.90}}{0.21}
& \meanstd{\underline{47.22}}{5.02} & \meanstd{\textbf{48.17}}{1.81} & \meanstd{\textbf{71.61}}{1.99} & \meanstd{\textbf{41.13}}{1.72}
& \meanstd{\underline{85.34}}{2.01} & \meanstd{\underline{40.48}}{1.33} & \meanstd{\underline{65.95}}{1.67} & \meanstd{\underline{36.30}}{1.04} \\

% \rowcolor{lightblue}\textbf{STEMFly}* 
% & \underline{72.23} & \underline{43.56} & \textbf{69.16} & \underline{38.14}
% & \underline{46.70} & \textbf{46.89} & \textbf{73.21} & \textbf{39.90}
% & \underline{87.49} & \underline{41.90} & \underline{67.14} & \underline{37.26} \\
\bottomrule
\end{tabular}
}

\end{table}

\end{samepage}

\clearpage
\section{Qualitative Case Studies}
\label{appendix:case_studies}
We present selected qualitative examples illustrating the revised evaluation protocol, MASV, and SAPI. Figure~\ref{fig:protocol_case_appendix} complements the protocol comparison in Fig.~\ref{fig:protocol_case_main}, while Figs.~\ref{fig:masv_case} and~\ref{fig:sapi_case} illustrate termination verification and obstacle-aware navigation, respectively.

\noindent\begin{minipage}{\linewidth}
\paragraph{Evaluation protocol.}
Figure~\ref{fig:protocol_case_appendix} shows an example in which the original evaluator's ``collision'' flag prematurely terminates flight. The revised protocol allows the UAV to continue toward the target.
\begin{figure}[H]
  \centering
  \includegraphics[width=\linewidth,pagebox=cropbox,clip]{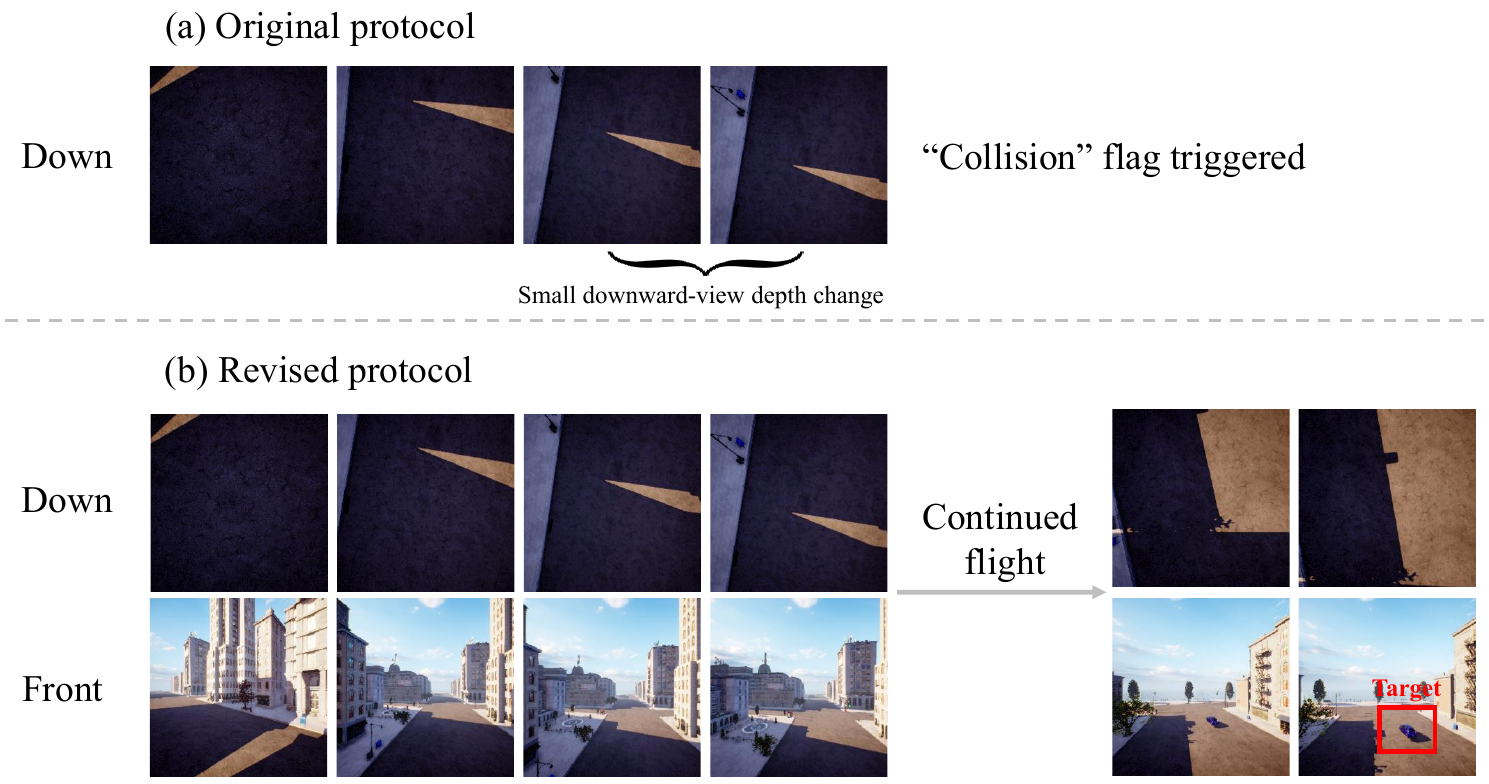}
  \caption{\textbf{Additional example of the revised evaluation protocol.} (a) A small downward-view depth change triggers the original evaluator's ``collision'' flag. (b) Under the revised protocol, the UAV continues toward the target. The panels show RGB observations rather than depth maps. Trajectory: 47703e1e-b8bb-49d3-ba51-d07f7ecae00d.}
  \label{fig:protocol_case_appendix}
\end{figure}
\end{minipage}\par\medskip

\noindent\begin{minipage}{\linewidth}
\paragraph{MASV.}
In Fig.~\ref{fig:masv_case}, an incorrect object triggers a candidate stop. MASV rejects this stop, allowing the UAV to continue toward the intended target.
\begin{figure}[H]
  \centering
  \includegraphics[width=0.85\linewidth,pagebox=cropbox,clip]{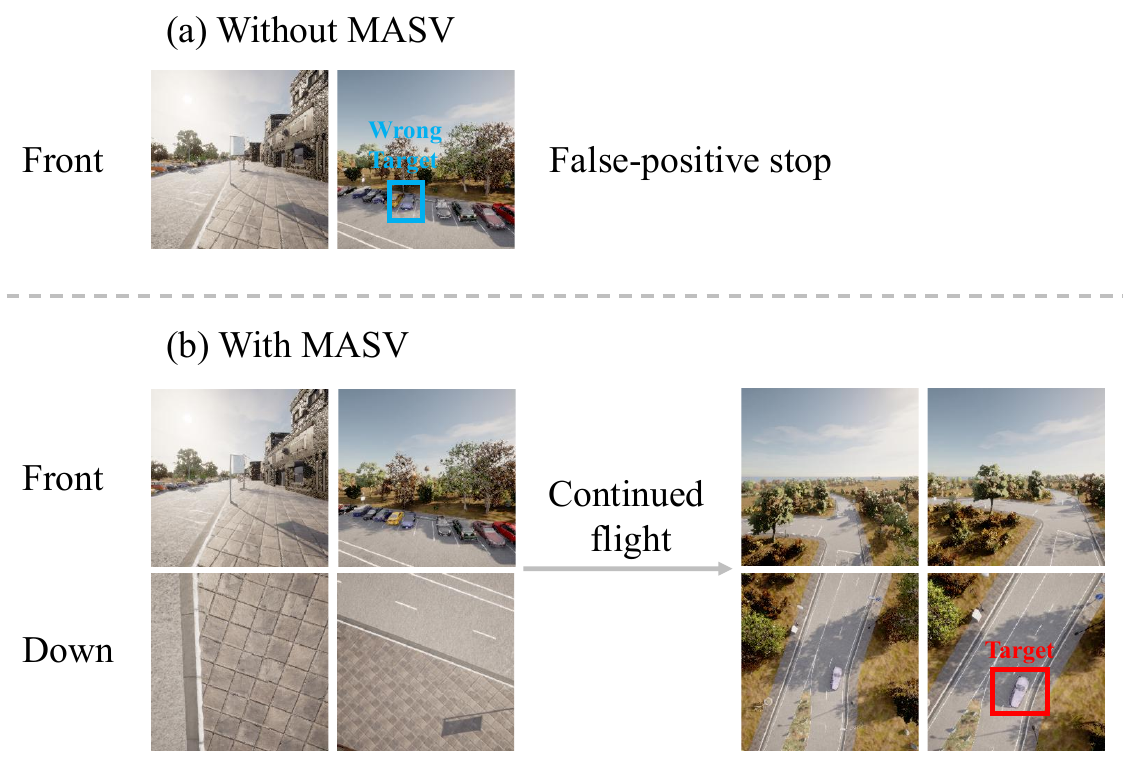}
  \caption{\textbf{MASV rejects a false-positive stop.} (a) Without MASV, the UAV stops at an incorrect object. (b) MASV rejects this stop, allowing continued flight toward the target. Cyan and red boxes mark the incorrect object and the target, respectively. Trajectory: c35c6d3e-51dd-4f0a-a766-4004039d9d2b.}
  \label{fig:masv_case}
\end{figure}
\end{minipage}\par\medskip

\noindent\begin{minipage}{\linewidth}
\paragraph{SAPI.}
Figure~\ref{fig:sapi_case} contrasts navigation with and without sensor prompts near a bridge structure. With SAPI, the UAV follows a path past the structure and continues toward the target.
\begin{figure}[H]
  \centering
  \includegraphics[width=\linewidth,pagebox=cropbox,clip]{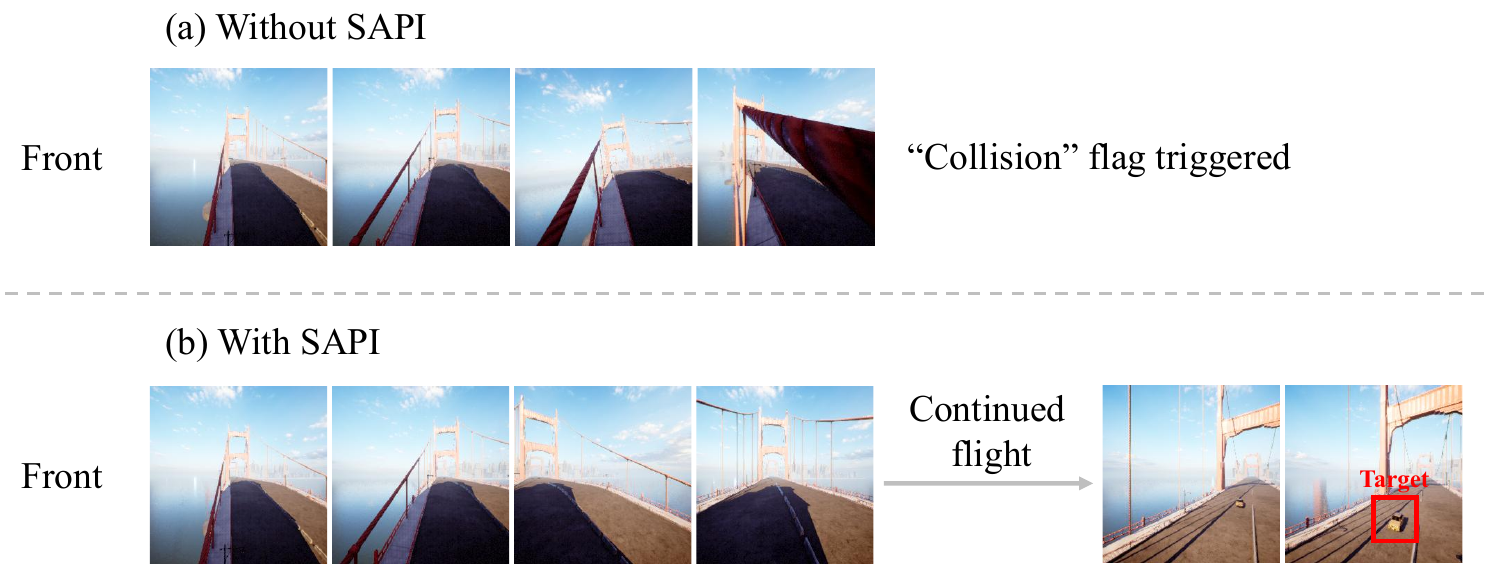}
  \caption{\textbf{SAPI supports obstacle-aware navigation.} (a) The run without SAPI approaches a bridge cable and triggers the evaluator's ``collision'' flag. (b) With SAPI, the UAV follows a different path past the bridge structure and continues toward the target. The red box marks the target. Trajectory: 2b562e4d-dcaf-4364-873a-544a613c99c3.}
  \label{fig:sapi_case}
\end{figure}
\end{minipage}\par\medskip

\clearpage
\section{Algorithms for TDFS and MASV}
Detailed pseudocode for TDFS and MASV is provided in Algorithms~\ref{alg:temporal_diversity} and~\ref{alg:memory_verify}, respectively.

\begin{algorithm}[H]
\caption{Temporal-Diversity Frame Selection}
\label{alg:temporal_diversity}
\begin{lstlisting}[
    language=Python,
    basicstyle=\ttfamily\fontsize{7.5pt}{8pt}\selectfont,
    backgroundcolor=\color{codebg},
    keywordstyle=\color{blue}\bfseries,
    commentstyle=\color{codegreen},
    numbers=left,
    numbersep=8pt,
    xleftmargin=15pt,
    frame=single,
    rulecolor=\color{white},
    breaklines=true,
    escapeinside={(*}{*)}
]
def TDFS(visual_sequence, K, patch_grid, tau):
    # K counts the current observation and selected history.
    valid_idx = get_valid_indices(visual_sequence)
    if not valid_idx:
        return []

    # Reserve one slot for the current observation.
    t_cur = valid_idx[-1]
    if K <= 1:
        return [t_cur]
    if len(valid_idx) <= K:
        return valid_idx

    # Seed the history buffer with the earliest K-1 steps.
    buffer = valid_idx[:K-1]

    for t in valid_idx[K-1:-1]:
        # Score diversity using only the front-view image at each step.
        sims = [MinPatchCosine(visual_sequence[t]['rgb'][0],
                              visual_sequence[bj]['rgb'][0], patch_grid)
                for bj in buffer]

        # If novel to every buffered step, replace its closest match.
        if max(sims) <= tau:
            buffer[argmax(sims)] = t

    # Return history in time order, followed by the current step.
    return sorted(buffer) + [t_cur]
\end{lstlisting}
\end{algorithm}

\begin{algorithm}[H]
\caption{Memory-Augmented Success Verification}
\label{alg:memory_verify}
\begin{lstlisting}[
    language=Python,
    basicstyle=\ttfamily\fontsize{7.5pt}{8pt}\selectfont,
    backgroundcolor=\color{codebg},
    keywordstyle=\color{blue}\bfseries,
    commentstyle=\color{codegreen},
    numbers=left,
    numbersep=8pt,
    xleftmargin=15pt,
    frame=single,
    rulecolor=\color{white},
    breaklines=true,
    escapeinside={(*}{*)}
]
def MASV_Verify(det_flag, crops, map_name, object_name,
                mem_bank, config):
    # Verify a candidate stop proposed by the original policy.
    if not det_flag:
        return False

    if not config.memory_enable:
        return det_flag

    if map_name is None or object_name is None:
        return det_flag

    # Choose the matching threshold for the current target category.
    tau_o, _ = get_memory_match_threshold(
        object_name, config.memory_match_threshold
    )

    # Compare detected crops with memory for this map and category.
    match, _, has_mem = mem_bank.match_detected_crops(
        crops, map_name, object_name, threshold_override=tau_o
    )

    if not has_mem:
        return det_flag

    # With memory, require both detection and a memory match.
    return det_flag and match
\end{lstlisting}
\end{algorithm}

% \section{Visualization}

% \section{The specificity of R2}
% `R2' denotes second-round results leveraging experience accumulated from the first round.
% To evaluate the long-term utility of episodic memory accumulation, we conduct a second-round evaluation (R2) in which the memory bank populated during the first inference pass is retained and carried into the second pass over the same test set. This simulates a realistic deployment scenario where a UAV agent accumulates navigational experience across repeated missions in overlapping environments. Crucially, the memory bank is populated solely from navigation outcomes during inference—no ground-truth labels are accessed—and thus does not constitute test-set leakage. The R2 setting is intended as an exploratory analysis of online experience accumulation rather than a primary performance claim.
% The effectiveness of episodic memory is further substantiated by multi-round evaluation. By leveraging experience accumulated during the first round, \textbf{STEMFly} exhibits consistent improvement in the second round, achieving additional gains of \textbf{2.71\%} in SR and \textbf{2.51\%} in SPL.

%%%%%%%%%%%%%%%%%%%%%%%%%%%%%%%%%%%%%%%%%%%%%%%%%%%%%%%%%%%%

\clearpage
\section*{NeurIPS Paper Checklist}

\begin{enumerate}

\item {\bf Claims}
    \item[] Question: Do the main claims made in the abstract and introduction accurately reflect the paper's contributions and scope?
    \item[] Answer: \answerYes{}{} % Replace by \answerYes{}, \answerNo{}, or \answerNA{}.
    \item[] Justification: All the claims in the abstract and introduction are accurately supported by experiment results (Sec. 4.2) and ablation experiment (Sec. 4.3). Limitations are discussed in Appendix A.

\item {\bf Limitations}
    \item[] Question: Does the paper discuss the limitations of the work performed by the authors?
    \item[] Answer: \answerYes{} % Replace by \answerYes{}, \answerNo{}, or \answerNA{}.
    \item[] Justification: Limitations are discussed in Appendix A, including various aspects.

\item {\bf Theory assumptions and proofs}
    \item[] Question: For each theoretical result, does the paper provide the full set of assumptions and a complete (and correct) proof?
    \item[] Answer: \answerNA{} % Replace by \answerYes{}, \answerNo{}, or \answerNA{}.
    \item[] Justification: Our work does not include theoretical results.

    \item {\bf Experimental result reproducibility}
    \item[] Question: Does the paper fully disclose all the information needed to reproduce the main experimental results of the paper to the extent that it affects the main claims and/or conclusions of the paper (regardless of whether the code and data are provided or not)?
    \item[] Answer: \answerYes{} % Replace by \answerYes{}, \answerNo{}, or \answerNA{}.
    \item[] Justification: Implementation details and hyperparameters are provided in Appendix B, and pseudocode is provided in Appendix G. The implementation and revised evaluation protocol are available through the code link in the abstract.

\item {\bf Open access to data and code}
    \item[] Question: Does the paper provide open access to the data and code, with sufficient instructions to faithfully reproduce the main experimental results, as described in supplemental material?
    \item[] Answer: \answerYes{} % Replace by \answerYes{}, \answerNo{}, or \answerNA{}.
    \item[] Justification: The dataset is public, and our implementation and revised evaluation protocol are available through the code link in the abstract. Experimental settings are provided in Appendix B.

\item {\bf Experimental setting/details}
    \item[] Question: Does the paper specify all the training and test details (e.g., data splits, hyperparameters, how they were chosen, type of optimizer) necessary to understand the results?
    \item[] Answer: \answerYes{} % Replace by \answerYes{}, \answerNo{}, or \answerNA{}.
    \item[] Justification: The specification is in Appendix B.

\item {\bf Experiment statistical significance}
    \item[] Question: Does the paper report error bars suitably and correctly defined or other appropriate information about the statistical significance of the experiments?
    \item[] Answer: \answerYes{} % Replace by \answerYes{}, \answerNo{}, or \answerNA{}.
    \item[] Justification: We report mean and sample standard deviation over three independent runs for STEMFly on both Test Unseen Object and Test Unseen Map under both protocols (Sec. 4.1 and comparison tables). Results without error bars are single-run point estimates.

\item {\bf Experiments compute resources}
    \item[] Question: For each experiment, does the paper provide sufficient information on the computer resources (type of compute workers, memory, time of execution) needed to reproduce the experiments?
    \item[] Answer: \answerYes{} % Replace by \answerYes{}, \answerNo{}, or \answerNA{}.
    \item[] Justification: The related information is explained in Appendices B and C.
    
\item {\bf Code of ethics}
    \item[] Question: Does the research conducted in the paper conform, in every respect, with the NeurIPS Code of Ethics \url{https://neurips.cc/public/EthicsGuidelines}?
    \item[] Answer: \answerYes{} % Replace by \answerYes{}, \answerNo{}, or \answerNA{}.
    \item[] Justification: The research complies with the NeurIPS Code of Ethics.

\item {\bf Broader impacts}
    \item[] Question: Does the paper discuss both potential positive societal impacts and negative societal impacts of the work performed?
    \item[] Answer: \answerNA{} % Replace by \answerYes{}, \answerNo{}, or \answerNA{}.
    \item[] Justification: There is no direct or indirect societal impact of the work performed.
    
\item {\bf Safeguards}
    \item[] Question: Does the paper describe safeguards that have been put in place for responsible release of data or models that have a high risk for misuse (e.g., pre-trained language models, image generators, or scraped datasets)?
    \item[] Answer: \answerNA{} % Replace by \answerYes{}, \answerNo{}, or \answerNA{}.
    \item[] Justification: Our work does not have such risks.

\item {\bf Licenses for existing assets}
    \item[] Question: Are the creators or original owners of assets (e.g., code, data, models), used in the paper, properly credited and are the license and terms of use explicitly mentioned and properly respected?
    \item[] Answer: \answerYes{} % Replace by \answerYes{}, \answerNo{}, or \answerNA{}.
    \item[] Justification: All datasets we use are properly cited.

\item {\bf New assets}
    \item[] Question: Are new assets introduced in the paper well documented and is the documentation provided alongside the assets?
    \item[] Answer: \answerYes{} % Replace by \answerYes{}, \answerNo{}, or \answerNA{}.
    \item[] Justification: We release the STEMFly implementation and revised evaluation protocol. Their methodology and implementation details are described in Sec. 3 and Appendices B and G; the code link is provided in the abstract.

\item {\bf Crowdsourcing and research with human subjects}
    \item[] Question: For crowdsourcing experiments and research with human subjects, does the paper include the full text of instructions given to participants and screenshots, if applicable, as well as details about compensation (if any)? 
    \item[] Answer: \answerNA{} % Replace by \answerYes{}, \answerNo{}, or \answerNA{}.
    \item[] Justification: Our work does not involve this issue.

\item {\bf Institutional review board (IRB) approvals or equivalent for research with human subjects}
    \item[] Question: Does the paper describe potential risks incurred by study participants, whether such risks were disclosed to the subjects, and whether Institutional Review Board (IRB) approvals (or an equivalent approval/review based on the requirements of your country or institution) were obtained?
    \item[] Answer: \answerNA{} % Replace by \answerYes{}, \answerNo{}, or \answerNA{}.
    \item[] Justification: Our work does not involve this issue.

\item {\bf Declaration of LLM usage}
    \item[] Question: Does the paper describe the usage of LLMs if it is an important, original, or non-standard component of the core methods in this research? Note that if the LLM is used only for writing, editing, or formatting purposes and does \emph{not} impact the core methodology, scientific rigor, or originality of the research, declaration is not required.
    %this research? 
    \item[] Answer: \answerYes{} % Replace by \answerYes{}, \answerNo{}, or \answerNA{}.
    \item[] Justification: LLMs work as a vital part of our work. The detailed usages are shown in Sec.3

\end{enumerate}

\end{document}